\documentclass[10pt,twocolumn,a4paper]{xingyuanzhi}

\projectname{NavBrain-VLN}
\reporttype{Technical Report}
\projectlogo{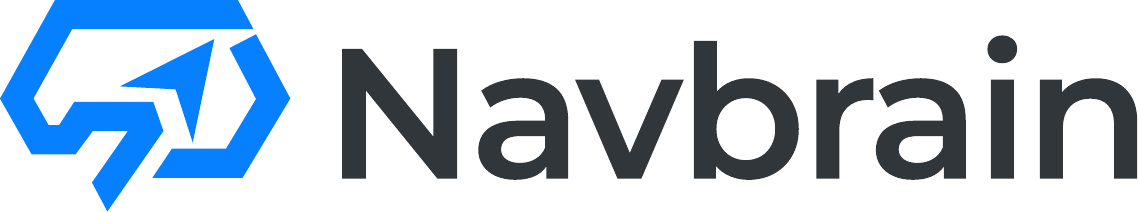}
\runningtitle{NavBrain-VLN Technical Report}
\title{NavBrain-VLN: A Self-Evolving and Collaborative System for Vision-Language Navigation}
\author{Navbrain Team}
\affiliation[]{XYZ Embodied AI}
\hypersetup{pdfauthor={}}

\usepackage{fvextra}
\usepackage{multicol}
\usepackage[bottom]{footmisc}
\usepackage{needspace}
\tcbuselibrary{skins,breakable}
\tcbset{supp prompt style/.style={
    enhanced,breakable,width=\linewidth,lines before break=3,
    colback=black!2,colframe=black!45,boxrule=0.4pt,arc=2pt,
    boxsep=0pt,left=8pt,right=8pt,top=9pt,bottom=5pt,
    before skip=5pt,after skip=4pt,
    coltitle=black,fonttitle=\sffamily\bfseries\small,
    attach boxed title to top left={xshift=8pt,yshift=-6pt},
    boxed title style={colback=black!10,colframe=black!45,boxrule=0.4pt,
        arc=1pt,boxsep=0pt,left=5pt,right=5pt,top=2pt,bottom=2pt},
    fontupper=\small,before upper={\raggedright\setlength{\parindent}{0pt}}
}}
\newtcolorbox[auto counter]{promptcard}[2][]{
    supp prompt style,title={Prompt \thetcbcounter\ --- #2},#1
}
\newtcolorbox{suppcodebox}[1]{enhanced,breakable,width=\linewidth,
    frame hidden,boxrule=0pt,sharp corners,colback=black!3,
    borderline west={1pt}{0pt}{black!45},boxsep=0pt,
    left=6pt,right=5pt,top=4pt,bottom=4pt,before skip=5pt,after skip=5pt,
    fontupper=\footnotesize,before upper={\textsf{\bfseries #1}\par\nobreak}}
\newcommand{\promptheading}[1]{\par\addvspace{4pt}{\footnotesize\bfseries #1\par}\nobreak}
\DefineVerbatimEnvironment{promptcode}{Verbatim}{
    fontsize=\footnotesize, breaklines=true, breakanywhere=true,
    breaksymbolleft={}, breaksymbolright={}, xleftmargin=0pt,
    listparameters={\setlength{\topsep}{2pt}\setlength{\partopsep}{0pt}}
}

\abstract{
NavBrain-VLN is a vision-language navigation system for continuous indoor environments. It combines Self-Evolving Learning during training with optional Collaborative Inference at decision time. The training process starts from difficulty-guided supervised learning, uses policy execution to identify and correct errors, and applies route-aware online reinforcement learning to emphasize unresolved physical choices. The system is trained on a multi-source corpus containing 970,209 instruction-conditioned decision samples from HM3D, MP3D, R2R, RxR, and ScaleVLN. At inference, the Navigation Policy acts by default and can request a frozen General-Purpose VLM to verify its cached proposal or provide a bounded correction of at most three high-level pixel-goal decisions. On R2R-CE val-unseen, the panoramic Navigation Policy reaches 79.3\% success, and Collaborative Inference reaches 82.5\%. On RxR-CE, the corresponding success rates are 83.8\% and 87.7\%. A separate physical-robot evaluation reports 26 successes in 30 trials (86.7\%) for the single-front-view Navigation Policy running offline onboard after simulation-only training. This robot result does not include General-Purpose VLM assistance.
}

\apptocmd{\mymaketitle}{%
  \par\begingroup\centering
    \includegraphics[width=\textwidth]{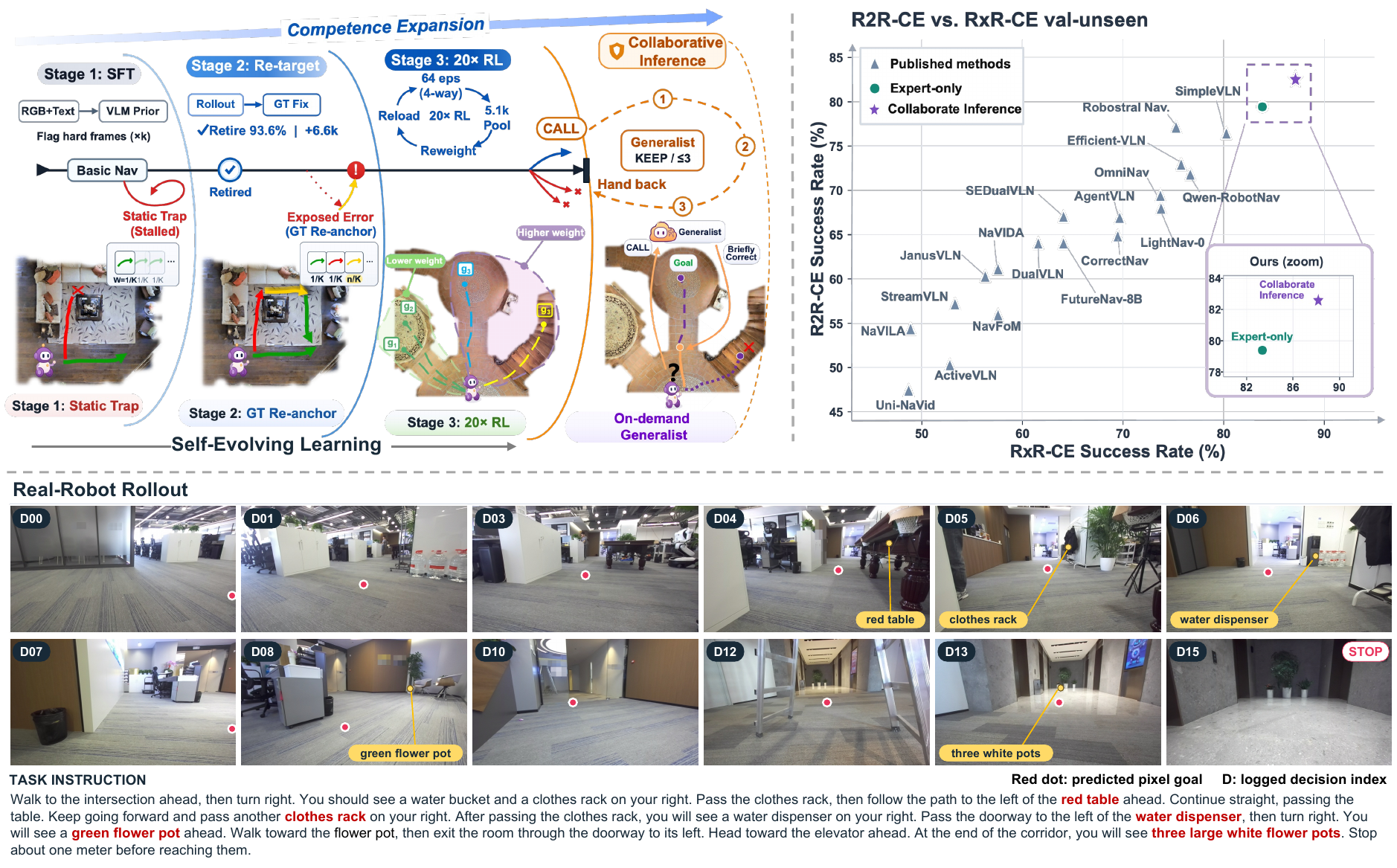}\par
    \captionof{figure}{NavBrain-VLN overview. The figure summarizes the training pathway, optional Collaborative Inference, and panoramic simulation results on R2R-CE and RxR-CE val-unseen. The figure also includes real-robot deployment of the single-view Navigation Policy.}
    \label{fig:report-overview}
  \par\endgroup
}{}{\PackageError{NavBrain-VLN}{Could not place the overview figure on the title page}{}}

\begin{document}
\onecolumn
\maketitle
\clearpage
\begingroup
\footnotesize
\setlength{\parskip}{0pt}
\setlength{\baselineskip}{10.5pt}
\setcounter{tocdepth}{2}
\tableofcontents
\endgroup
\clearpage
\twocolumn
\raggedbottom

\section{Introduction}
\label{sec:introduction}

\subsection{Background and Motivation}
Vision-and-Language Navigation (VLN) asks an embodied agent to follow natural-language instructions using visual observations. In continuous indoor environments, the agent repeatedly chooses where to look and move, resolves junctions and room transitions, recovers from route deviations, and determines when it has arrived~\cite{anderson2018vision,krantz2020beyond}. Each decision contributes differently to learning. A fixed training emphasis can continue to allocate updates to situations the current policy handles reliably while giving too little attention to errors that emerge as its behavior changes.

\subsection{Challenges in Continuous VLN}
Offline examples cannot fully predict which decisions will remain difficult after a policy is trained. Execution exposes errors under the policy's own state distribution, and those errors can shift as the model improves. A training procedure should therefore use initial difficulty estimates as a starting point, then update its priorities from observed behavior. At inference, consulting a stronger model at every decision would add latency and interaction cost, so assistance should be requested selectively while the Navigation Policy retains control by default.

\subsection{Related Progress and Technical Motivation}
Recent generalist navigation work includes OctoNav~\cite{gao2026octonav}. Prior work has also expanded VLN data and improved how training experience is selected and revised. ScaleVLN broadens instruction--trajectory coverage, while feedback-driven data pipelines such as SRDF and SID use policy behavior to refine examples~\cite{wang2023scalevln,wang2025srdf,li2025sid}. Hard-example mining, prioritized replay, and curriculum learning allocate updates using loss, replay value, or task difficulty~\cite{shrivastava2016ohem,schaul2016per,jiang2021plr,zhang2021vlncurriculum}. DAgger addresses execution-induced distribution shift by collecting expert supervision at states visited by the learner~\cite{ross2011dagger}. These lines motivate a training process that revisits which decisions matter as the Navigation Policy changes.

A separate line of work improves navigation by reusing context, adapting action execution, combining complementary models, or deferring uncertain cases for additional expertise~\cite{wei2026streamvln,wang2026livevln,wang2026ssmen,wei2025dualvln,mozannar2020defer,chi2020justask,qiao2024copilot,zhong2026rrr}. Such systems differ in what information is requested and which model retains control. NavBrain-VLN pairs a navigation-first policy with an optional General-Purpose VLM that checks a cached proposal and can briefly take over when correction is needed.

\subsection{NavBrain-VLN Overview and Contributions}
NavBrain-VLN is organized around two complementary capabilities. \textbf{Self-Evolving Learning} is a training-time feedback process: initial difficulty annotations guide learning, policy execution reveals remaining errors, and online optimization shifts emphasis toward unresolved physical route choices. It does not update model parameters during the reported robot deployment. \textbf{Collaborative Inference} is an inference-time mechanism: the Navigation Policy acts by default and emits a learned \texttt{CALL} signal when it requests help. A frozen General-Purpose VLM either approves the cached proposal or performs a bounded correction before returning control. The simulation and physical-robot evaluations exercise these capabilities separately.

The report makes four contributions:
\begin{itemize}
  \item It presents NavBrain-VLN as an integrated navigation system, with explicit interfaces for the Navigation Policy, optional General-Purpose VLM assistance, simulation waypoint control, and physical-robot execution.
  \item It documents a multi-source training corpus with 970,209 instruction-conditioned decision samples from HM3D, MP3D, R2R, RxR, and ScaleVLN, including ground-truth pixel-goal targets and difficulty annotations.
  \item It details a three-stage training procedure that moves from difficulty-guided supervised learning to execution-grounded correction and route-aware online reinforcement learning.
  \item It evaluates Navigation Policy and Collaborative Inference in simulation and reports a separate offline, zero-shot deployment of the single-front-view Navigation Policy on an AgiBot D1 Edu robot.
\end{itemize}

Figure~\ref{fig:report-overview} summarizes the training pathway, optional Collaborative Inference, and simulation results. The physical-robot evaluation is reported separately in Section~\ref{sec:robot-deployment-results} and uses the Navigation Policy alone.

\section{NavBrain-VLN System Overview}
\label{sec:system}

\begin{figure*}[t]
  \centering
  \includegraphics[width=\textwidth]{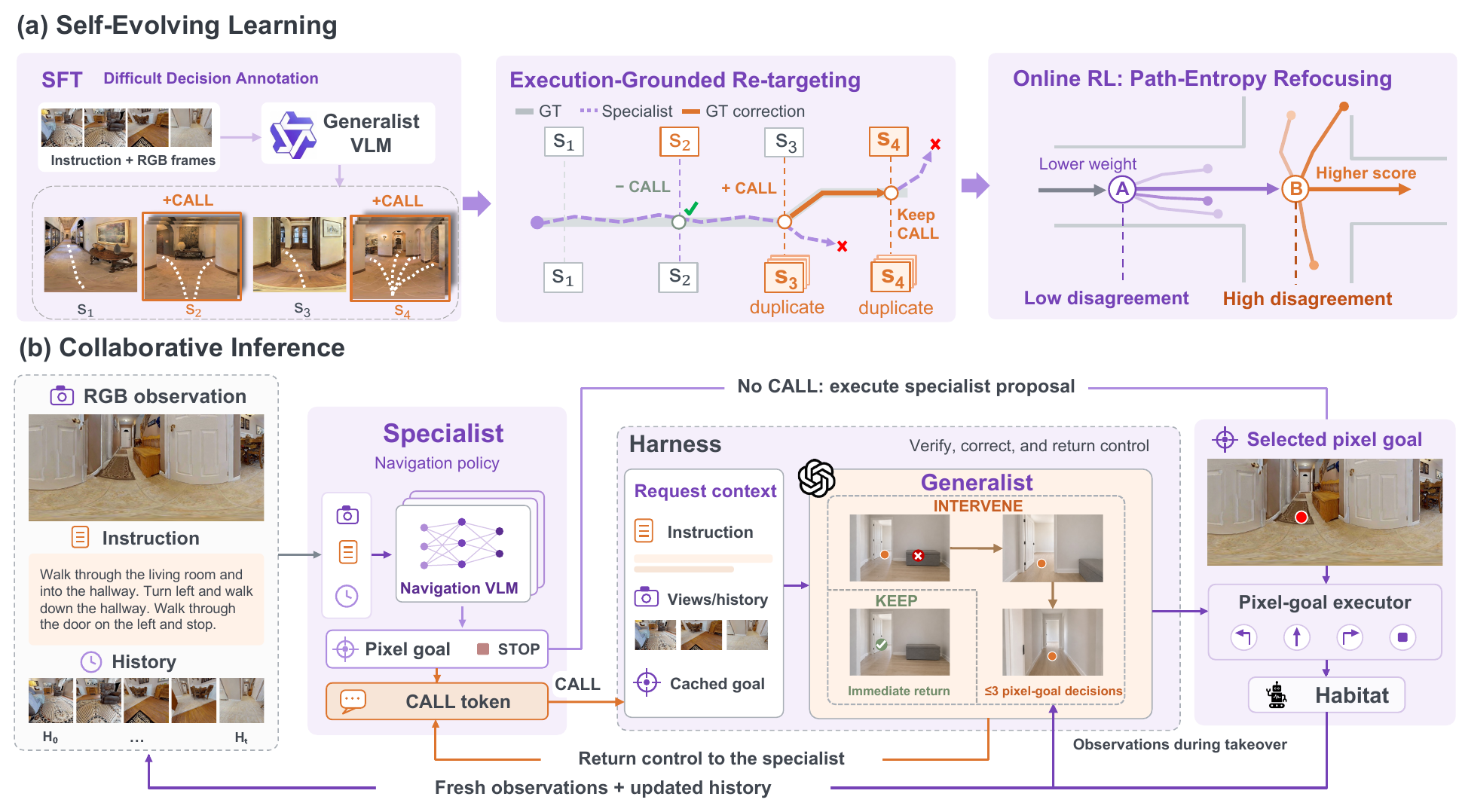}
  \caption{NavBrain-VLN system architecture. The training pathway uses difficulty-guided SFT, execution-grounded resampling, and route-aware online RL. At inference, the Navigation Policy runs by default and can request a General-Purpose VLM to verify or briefly correct a proposal.}
  \label{fig:system-architecture}
\end{figure*}

Figure~\ref{fig:system-architecture} summarizes the three training stages and the optional inference-time assistance path.

\subsection{Design principles and system roles}
NavBrain-VLN separates three responsibilities. The Navigation Policy produces a pixel-goal proposal or \texttt{STOP} and a binary request signal. A frozen General-Purpose VLM is an optional reviewer that receives a request only when the policy emits \texttt{CALL}. Execution is handled by an environment-specific controller. The Habitat waypoint controller and the physical robot's depth-projection and Nav2 chain are distinct implementations and are described separately.

\subsection{Navigation Policy interface}
At decision step \(t\), the policy receives a natural-language instruction \(I\), current visual observation \(o_t\), and observation history \(h_t\). It produces a navigation action \(a_t\) and binary request signal \(c_t\):
\begin{equation}
\begin{aligned}
(a_t,c_t)&\sim\pi_\theta(\cdot\mid I,o_t,h_t),\\
a_t&\in\{(u,v),\texttt{STOP}\}, \qquad c_t\in\{0,1\}.
\end{aligned}
\label{eq:policy-interface}
\end{equation}
The pixel goal \((u,v)\) identifies a target in the selected input image, with each coordinate represented on a normalized 0--1000 scale. The Navigation Policy always produces its own proposal. \texttt{CALL} determines whether that proposal is executed immediately or sent for review.

\subsection{System interfaces and information flow}
At inference, the Navigation Policy maps the instruction, current visual observation, and history to a pixel goal or \texttt{STOP}, together with a binary \texttt{CALL} signal. Without a request, its proposal goes directly to the active controller. When assistance is requested, a frozen General-Purpose VLM reviews the decision context and returns \texttt{KEEP} or \texttt{INTERVENE}. The accepted goal then passes to the environment-specific executor: Habitat uses depth and camera pose to produce simulator actions, while physical deployment projects the goal to a map-frame waypoint for Nav2 and the chassis.

During training, policy outputs and simulator execution update the Navigation Policy and its request supervision. At inference, no training loop runs. The selected controller executes the accepted pixel goal using the interface available in that environment.

\subsection{Habitat Waypoint Controller and Simulation Execution}
\label{sec:habitat-controller}

\paragraph{A common control interface.}
The Navigation Policy produces a pixel goal or \texttt{STOP}, together with a binary \texttt{CALL} signal. With \texttt{CALL}=0, the proposal is executed directly. With \texttt{CALL}=1, it is cached before execution: \texttt{KEEP} executes the cached proposal, whereas \texttt{INTERVENE} replaces it with a correction from the General-Purpose VLM. Both policies use the same waypoint controller after projection through the camera associated with their respective input images.

\paragraph{Perspective pixel-to-waypoint projection.}
For a normalized target $(u,v)\in\{0,\ldots,1000\}^2$ in a selected current view of size $W\times H$, the image indices are
\begin{equation}
\begin{aligned}
x&=\operatorname{round}\!\left(u(W-1)/1000\right),\\
y&=\operatorname{round}\!\left(v(H-1)/1000\right).
\end{aligned}
\end{equation}
Given co-registered axial depth $d(x,y)$ and pinhole intrinsics, the camera-frame point is
\begin{equation}
\mathbf p_c=d(x,y)
\begin{bmatrix}
(x-c_x)/f_x\\ -(y-c_y)/f_y\\ -1
\end{bmatrix}.
\end{equation}
Habitat uses right, up, and forward directions of $+x$, $+y$, and $-z$. Camera and agent poses give
\begin{equation}
\begin{aligned}
\mathbf p_w&=R_{wc}\mathbf p_c+\mathbf t_{wc},\\
\mathbf p_a&=R_{wa}^{\mathsf T}(\mathbf p_w-\mathbf t_{wa}).
\end{aligned}
\end{equation}
The four perspective cameras use $512\times512$ images, horizontal and vertical fields of view of $100^\circ$, a downward pitch of $30^\circ$, and height 1.25 m. FRONT, LEFT, RIGHT, and BACK have relative yaws of $0^\circ$, $90^\circ$, $-90^\circ$, and $180^\circ$. Thus, $c_x=c_y=255.5$ and $f_x=f_y=512/[2\tan(50^\circ)]$. Depth is denormalized using the configured 0--10 m range. Non-finite, zero, or saturated depth is rejected. Each target is bound to its observation ID and selected camera.

\paragraph{Panorama adapter.}
For the panoramic Navigation Policy, the $2160\times720$ crop covers $360^\circ$ horizontally and elevations from $+30^\circ$ to $-90^\circ$. Its model input is resized to $2112\times704$; normalized coordinates map back to the original crop. At decoded pixel $(x,y)$, the renderer's pixel-center convention gives
\begin{equation}
\begin{aligned}
\lambda&=2\pi(x+0.5)/2160-\pi,\\
\epsilon&=\pi/2-\pi(y+360+0.5)/1080,\\
\mathbf r&=(\sin\lambda\cos\epsilon,\ \sin\epsilon,\
-\cos\lambda\cos\epsilon)^{\mathsf T}.
\end{aligned}
\end{equation}
The stored cubemap-face axial depth $d_f$ is converted to ray distance $\rho=d_f/\max_i|r_i|$. The world waypoint is obtained by transforming $\rho\mathbf r$ with the panorama camera pose. This is the same depth convention used in the offline projection pipeline in Section~\ref{sec:pixel-goal-verification}.

\paragraph{From a waypoint to native actions.}
The controller checks target validity and connectivity on the Habitat navigation mesh. The panoramic adapter additionally checks local surface geometry and the NavMesh snap offset; the perspective adapter checks vertical plausibility. Valid targets are passed to Habitat's \texttt{ShortestPathFollower}, which selects \texttt{MOVE\_FORWARD} (0.25 m), \texttt{TURN\_LEFT}, or \texttt{TURN\_RIGHT} ($15^\circ$). The waypoint tolerance is 0.20 m in the horizontal plane. A local follower \texttt{STOP} closes the current waypoint action; episode termination follows a policy-level \texttt{STOP}. Invalid targets and unsuccessful execution are recorded as feedback.

The controller uses simulator geometry to reach the predicted waypoint. Model context consists of visual observations, the instruction, proposals, and execution feedback; task-goal coordinates and reference routes remain evaluation or training information.

\section{Core Technical Capabilities}
\label{sec:capabilities}

\subsection{Self-Evolving Learning}
\label{sec:self-evolving}

Self-Evolving Learning updates the training emphasis in response to the Navigation Policy's observed behavior. Difficulty annotation supplies an initial prior over decisions that are likely to require careful visual reasoning. A simulator rollout then tests those decisions under the learned policy. Valid decisions remain useful autonomous examples, while verified deviations reveal where the policy still needs correction. Online reinforcement learning continues the process by emphasizing decisions where candidate actions imply distinct physical routes and those routes differ in local quality. The focus therefore changes with the policy rather than remaining tied to the original difficulty labels.

This capability operates during training. Once a checkpoint is deployed, its parameters remain fixed during the reported robot trials. The detailed objectives, feedback rules, route grouping, and update weights are given in Section~\ref{sec:training}.

\subsection{Collaborative Inference}
\label{sec:collaborative-inference}

\subsubsection{Learned CALL and request context}
The Navigation Policy retains control by default. It emits a navigation proposal and a binary \texttt{CALL} signal in the same response. Without a request, the proposal proceeds directly to the active controller. With \texttt{CALL}, the system caches the proposal and sends a request to a frozen General-Purpose VLM. The request contains the instruction, synchronized current views, a bounded sample of past observations, the cached proposal, and recent controller feedback. Historical proposals are tied to their source observation and view so that pixel coordinates remain interpretable.

\subsubsection{KEEP and INTERVENE}
The General-Purpose VLM returns either \texttt{KEEP}, which approves the cached proposal, or \texttt{INTERVENE}, which supplies a replacement target in a selected current view. A response is accepted only when its observation identifier, decision type, view identifier, pixel bounds, and intervention horizon pass validation. The target is a pixel goal or \texttt{STOP}. Appendix~\ref{sec:supp_full_prompts} reproduces the complete trajectory-instruction generation and self-check prompts, together with auxiliary observation and repair prompts. The validated request fields and output constraints define the Collaborative Inference interface.

\begin{figure}[!t]
  \centering
  \includegraphics[width=\columnwidth]{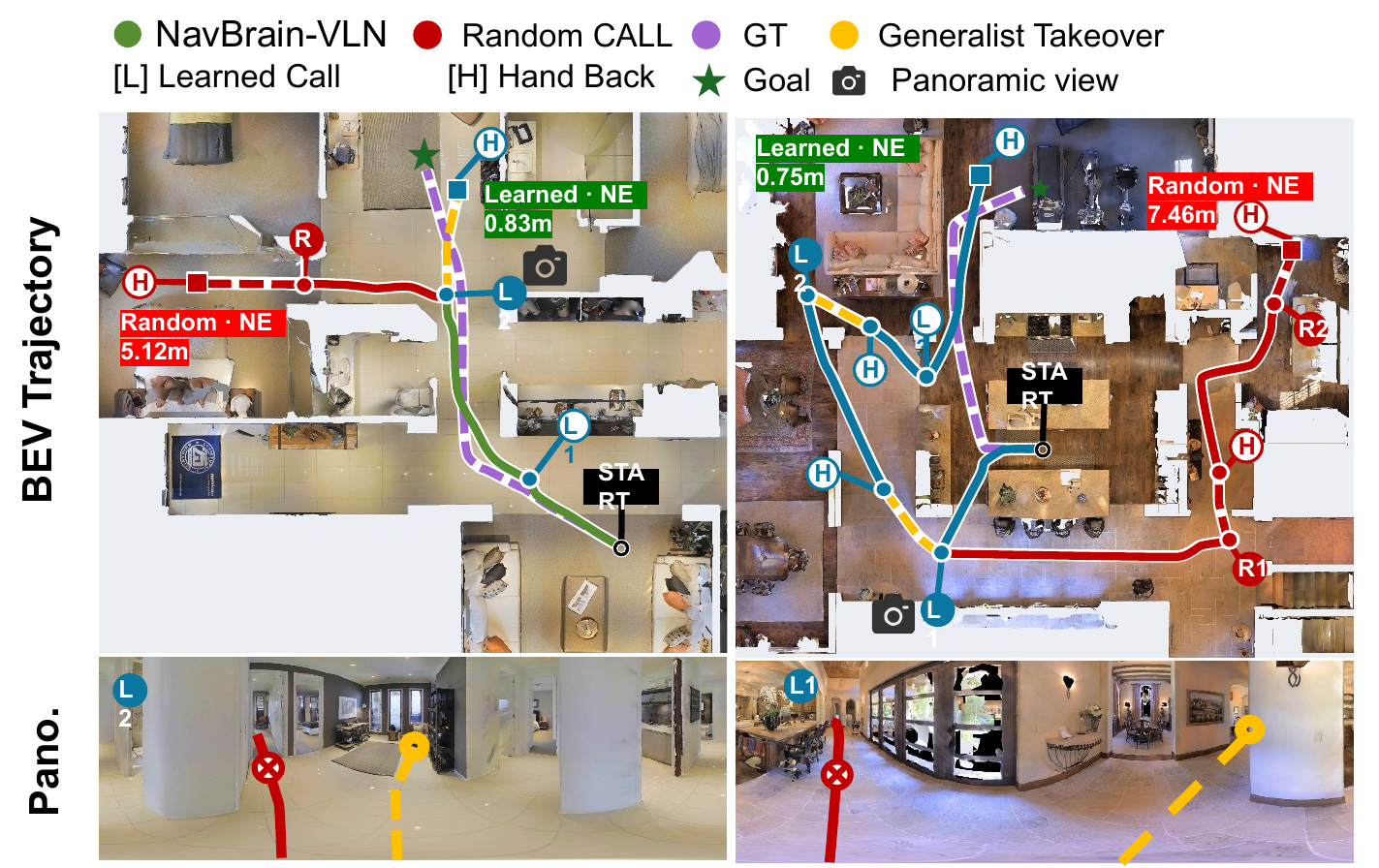}
  \caption{Simulation examples of learned request verification and random \texttt{CALL}. Learned requests can preserve a valid policy proposal with \texttt{KEEP} or route a correction through the General-Purpose VLM, followed by control hand-back.}
  \label{fig:collaborative-cases}
\end{figure}

\subsubsection{Bounded intervention and control hand-back}
An \texttt{INTERVENE} response sets an initial horizon \(N_t\in\{1,2,3\}\). The first corrective decision counts toward this limit. If the horizon allows further decisions, the General-Purpose VLM receives fresh observations and actual execution feedback while the horizon remains fixed. A pixel goal may require multiple low-level simulator actions. At the end of the horizon, control returns to the Navigation Policy, which makes a fresh decision from the updated observation and history.

The learned gate requests help on 22\% of Navigation Policy decisions in the reported R2R-CE simulation. This selective request rate limits General-Purpose VLM use; the intervention horizon bounds control transfer but does not guarantee success after a correction.

\section{Navigation Data}
\label{sec:data}

We train on 970,209 instruction-conditioned navigation decisions, combining self-generated tasks in HM3D and MP3D with the original instructions and reference routes from R2R, RxR, and ScaleVLN~\citep{ramakrishnan2021hm3d,chang2017matterport3d,anderson2018vision,ku2020rxr,wang2023scalevln}. \mbox{R2R-CE} and \mbox{RxR-CE} denote the continuous-environment versions of R2R and RxR. We use their training splits, restricting RxR training to the en-US guide subset, and evaluate on their val-unseen splits. Table~\ref{tab:dataset-scope} reports counts by source before training-loader resampling. The corpus contains 61,029 source instructions and spans 861 unique scenes after accounting for overlap across sources. Self-generated HM3D and MP3D tasks contribute 59.2\% of the decisions.

\begin{table*}[t]
\centering\small
\caption{Source-level scope of the NavBrain-VLN base training corpus before training-loader resampling. Camera-height renderings count as task variants. Scene counts are source-specific and are not additive.}
\label{tab:dataset-scope}
\setlength{\tabcolsep}{4pt}
\renewcommand{\arraystretch}{1.08}
\begin{tabular*}{\textwidth}{@{\extracolsep{\fill}}lrrrrrr@{}}
\toprule
\textbf{Source} & \textbf{Scenes} & \textbf{Base routes} & \textbf{Task variants} & \textbf{Source instr.} & \textbf{Task--instr. pairs} & \textbf{Decision samples} \\
\midrule
R2R-CE & 61 & 3,574 & 7,140 & 10,732 & 21,440 & 153,787 \\
RxR-CE & 59 & 6,495 & 12,940 & 6,495 & 12,940 & 158,752 \\
Generated HM3D & 800 & 19,935 & 39,778 & 19,935 & 39,778 & 369,860 \\
Generated MP3D & 61 & 9,861 & 19,672 & 9,861 & 19,672 & 204,096 \\
ScaleVLN (HM3D) & 776 & 14,006 & 14,006 & 14,006 & 14,006 & 83,714 \\
\midrule
Total & --- & 53,871 & 93,536 & 61,029 & 107,836 & 970,209 \\
\bottomrule
\end{tabular*}
\end{table*}

\subsection{Dataset units and scale}

The corpus contains 53,871 base route identities, 93,536 physical task variants, 61,029 source-instruction identities, 107,836 task--instruction pairs, 867,639 physical decision states, and 970,209 instruction-conditioned decision samples. These are distinct counting units. A base route identifies the underlying route; camera-height renderings count as task variants rather than independent routes. A physical decision state may appear under multiple instructions, so the 970,209 instruction--decision samples are not the number of unique physical states. The counts describe the base corpus before training-loader resampling and exclude simulator-collected corrections and online RL rollouts. Source-specific scene counts overlap and are not additive.

\subsection{Route and instruction construction}

For self-generated tasks, reachable start and goal positions are sampled on existing scene NavMeshes. A Habitat follower executes each route and records ordered RGB observations, poses, and actions. An offline Qwen-3.8-27B annotator receives the route identity, observed landmarks, executed motion, and terminal-location record, then writes an English instruction grounded in that evidence. A checking stage compares the candidate instruction with the recorded route and stopping location and rejects or revises inconsistent outputs. The process reuses existing HM3D and MP3D scenes and does not synthesize new 3D scenes.

R2R, RxR, and ScaleVLN retain their original instructions and reference routes. All sources then pass through a common GT-guided demonstration-construction stage. Waypoints are sampled from the ordered GT trajectory and projected into the current panoramic image to create pixel-goal targets. Depth, traversability, route progress, and controller trials verify candidate targets. The selected action chain is replayed from its initial state, and only episodes that pass image-quality, route-adherence, collision, and endpoint checks are retained. Accepted demonstrations have zero recorded collisions, terminal \texttt{STOP} within \(0.25\,\mathrm{m}\) of the goal, pixel-goal arrival within \(0.20\,\mathrm{m}\) horizontally, and execution within \(0.12\,\mathrm{m}\) of the 3D GT route corridor.

The panoramic input is \(2160\times720\), with up to eight strictly past front views. Pixel-goal coordinates are quantized to \([0,1000]\); the action target is a coordinate or \texttt{STOP}. GT routes define navigation targets. Difficulty annotations form a separate label stream and do not change the action target.

\begin{figure*}[t]
\centering
\includegraphics[width=\textwidth]{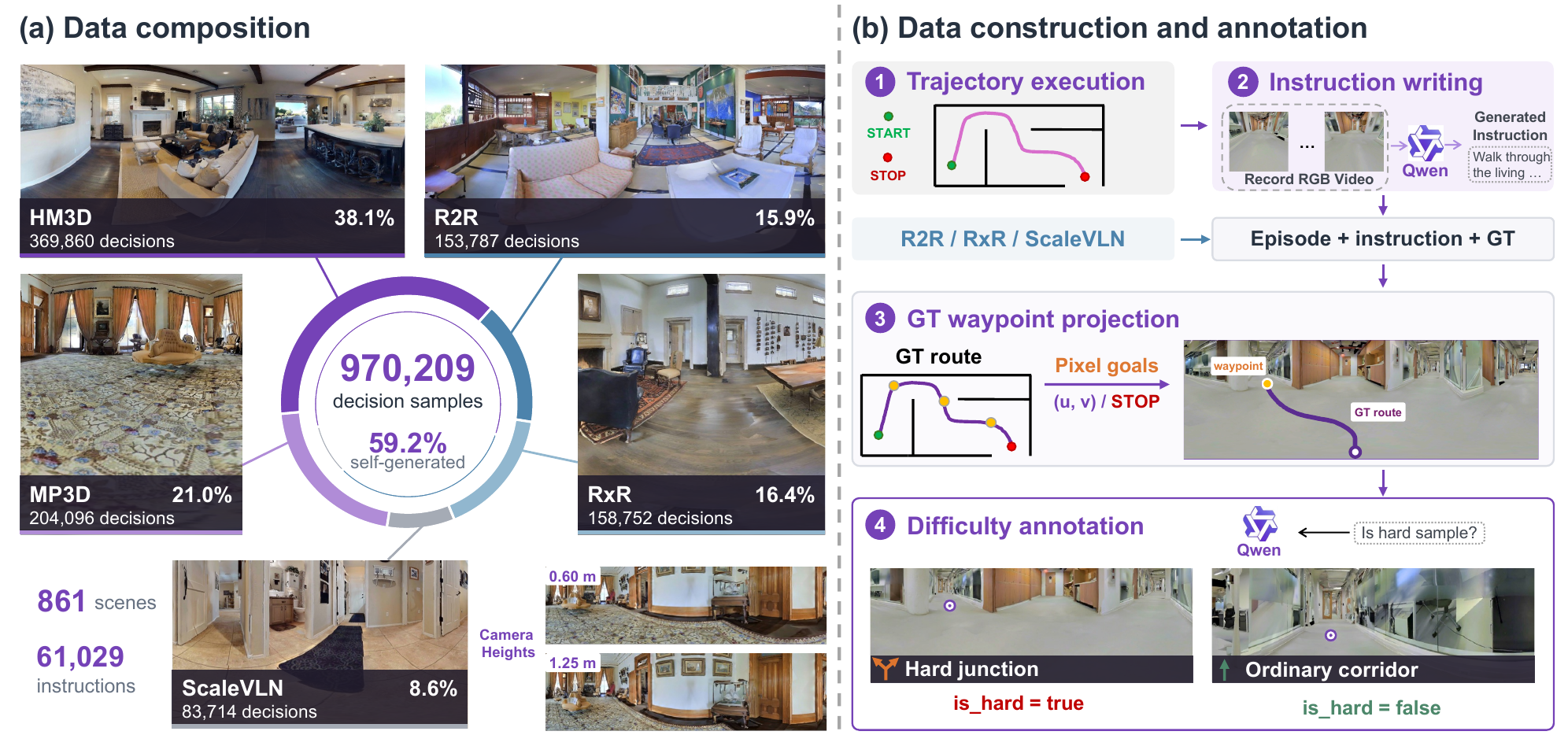}
\caption{Multi-source navigation data and annotation pipeline. The left panel summarizes the 970,209 base decision samples. The right panel shows route execution, instruction writing, GT pixel-goal construction, and difficulty annotation.}
\label{fig:data}
\end{figure*}

\subsection{Offline difficulty annotation}

After demonstrations are frozen, the offline Qwen-3.8-27B annotator receives each instruction and the complete chronological sequence of decision frames. It selects decisions that are difficult to resolve from the observation available at that point, prioritizing multi-branch junctions, stair transitions, and ambiguities involving landmarks, occlusion, or history. The route-level annotation quota is
\begin{equation}
\mathcal{E}_{\tau}=\{0,\ldots,T\},\qquad
K_{\tau}=\min\!\left\{|\mathcal{E}_{\tau}|,\ 1+\left\lfloor\frac{L_{\tau}}{8\,\mathrm{m}}\right\rfloor\right\},
\label{eq:annotation-quota}
\end{equation}
where \(L_{\tau}\) is the length of the ordered GT route. The initial decision and terminal \texttt{STOP} are eligible, and the quota is applied independently to each instruction. The annotator sees the full sequence as offline context but is instructed to judge each decision from the evidence available at that point, disregarding hindsight. Instructions sharing a route may therefore receive different difficulty labels. For each route-level request, the annotator receives the route's instructions and chronological decision images. Each candidate card contains a native-resolution \(720\times720\) crop centered on the expert goal, a \(720\times240\) panoramic overview, the marked goal pixel, and its bearing relative to the agent. For each instruction, the annotator selects exactly \(K_\tau\) distinct decision indices and provides a short reason for every selection. It prioritizes multi-branch junctions, stair transitions, and then ambiguities involving landmarks, occlusion, or observation history. Adjacent decisions are not removed by a fixed temporal window; the validator checks eligibility, cardinality, unique indices, and a reason for each selection.

Among 754,471 labeled interior decisions, 207,911 are marked difficult. Initial and terminal decisions participate in the annotation protocol but are excluded from these interior-decision proportions. Missing or failed annotations remain unknown and are masked during training. Table~\ref{tab:hard-labels-by-source} gives the source-wise counts.

\begin{table*}[t]
\centering\small
\caption{Offline difficulty labels for instruction-conditioned interior decisions before loader oversampling. Initial and terminal decisions are excluded.}
\label{tab:hard-labels-by-source}
\setlength{\tabcolsep}{5pt}
\renewcommand{\arraystretch}{1.06}
\begin{tabular*}{\textwidth}{@{\extracolsep{\fill}}lrrrr@{}}
\toprule
\textbf{Source} & \textbf{Hard} & \textbf{Not hard} & \textbf{Labeled decisions} & \textbf{Hard (\%)} \\
\midrule
R2R-CE & 36,618 & 74,289 & 110,907 & 33.02 \\
RxR-CE & 32,509 & 100,297 & 132,806 & 24.48 \\
Generated HM3D & 74,567 & 215,737 & 290,304 & 25.69 \\
Generated MP3D & 45,593 & 119,159 & 164,752 & 27.67 \\
ScaleVLN (HM3D) & 18,624 & 37,078 & 55,702 & 33.44 \\
\midrule
Total & 207,911 & 546,560 & 754,471 & 27.56 \\
\bottomrule
\end{tabular*}
\end{table*}

\begin{figure}[!t]
\centering
\includegraphics[width=0.9\columnwidth]{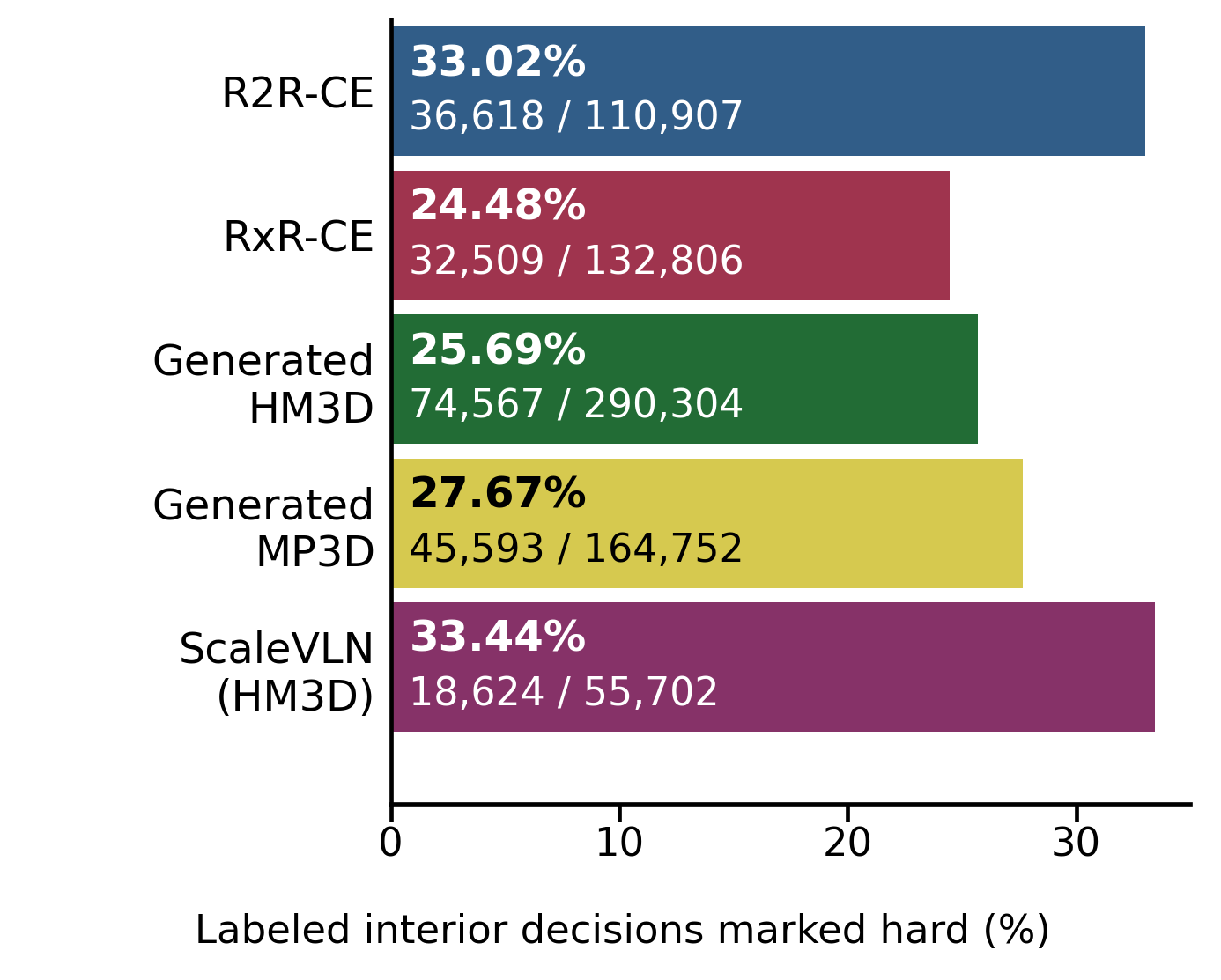}
\caption{Proportion of explicitly labeled interior decisions marked difficult. Annotations are instruction-conditioned and counts precede loader oversampling.}
\label{fig:hard-decisions}
\end{figure}

The source-specific hard-label proportions range from 24.48\% for RxR-CE to 33.44\% for ScaleVLN. Figure~\ref{fig:hard-decisions} visualizes the same counts.

\subsection{Ground-Truth Pixel-Goal Projection and Verification}
\label{sec:pixel-goal-verification}

We construct pixel-goal supervision by projecting candidates sampled along an ordered ground-truth (GT) route and verifying their execution in the simulator. A projected waypoint is accepted only if its quantized pixel identifies a geometrically valid, traversable surface and the controller can reach the resulting target while remaining close to the GT route. This section describes the panoramic pipeline. All distances are in meters; the world coordinate system uses the Y axis as up and the XZ plane as the horizontal plane.

\subsubsection{Ordered GT candidate sampling}

Let \(G=(g_0,\ldots,g_M)\) denote the ordered dense GT polyline and \(g_M\) the canonical episode endpoint. At each decision state, we maintain the index of the next unreached GT anchor. Starting from the current agent position, we concatenate NavMesh shortest paths to this anchor and subsequent anchors in their original order. Candidate points are sampled along these local paths at intervals of at most 0.20 m, within a cumulative look-ahead distance of 5.0 m. The nominal minimum candidate progress is 0.30 m. To handle short remaining segments, we also include the next anchor when its remaining path length lies between 0.10 m and 0.30 m. Thus, candidate construction follows the ordered reference route rather than replacing it with a single shortest path to the final goal.

Each candidate retains its associated GT anchor index. During execution verification, intermediate anchors bypassed by a farther candidate must lie within 0.25 m of the executed 3D motion polyline. The planner advances the reference index only after the corresponding anchor-reach or passage check. These checks assess reference-route coverage within each controller execution; anchor order is maintained between planner updates.

Candidates yielding the same quantized pixel are deduplicated. Remaining candidates are ranked first by NavMesh obstacle-clearance tiers (0.30, 0.20, 0.10, and 0 m), then by decreasing route progress, and finally by proximity to the panorama's forward-facing horizontal center. These clearance tiers determine candidate ranking.

\subsubsection{Quantized projection, depth consistency, and traversability}

\textbf{Projection.} The native equirectangular image has resolution \(W_n\times H_n=2160\times1080\). Removing its top \(c=360\) rows yields a \(W\times H=2160\times720\) image spanning 360\ensuremath{^\circ} horizontally and elevations from approximately +30\ensuremath{^\circ} to \ensuremath{-}90\ensuremath{^\circ}. Given a candidate \(w\) and camera-to-world pose \((R,t)\), define

\begin{equation}
\begin{aligned}
(X,Y,Z)^\top &= R^\top(w-t),\\
\theta &= \operatorname{atan2}(X,-Z),\\
\phi &= \arcsin\!\left(\frac{Y}{\lVert w-t\rVert_2}\right).
\end{aligned}
\end{equation}

Its image coordinates are

\begin{equation}
\begin{aligned}
x &= \left[\frac{W_n(\theta+\pi)}{2\pi}-\frac12\right]\bmod W_n,\\
y &= \frac{H_n(\pi/2-\phi)}{\pi}-\frac12-c.
\end{aligned}
\end{equation}

Candidates outside the retained vertical window, including a three-pixel border, are rejected. Coordinates are encoded as integer labels

\begin{equation}
(u,v)=\operatorname{round}\!\left(1000\frac{x}{W-1},\;1000\frac{y}{H-1}\right).
\end{equation}

We then decode this integer label to image indices \((\hat x,\hat y)\). All subsequent depth and surface checks use this decoded pixel, so the verified target corresponds to the stored supervision after quantization.

\textbf{Depth consistency.} We retrieve native depth at \((\hat x,\hat y+c)\) and reject invalid or saturated readings. The configured depth range is 0--10 m. The calibrated panoramic renderer stores cubemap-face axial depth \(d_f\), rather than radial range. For the unit spherical ray

\begin{equation}
r=(\sin\theta\cos\phi,\;\sin\phi,\;-\cos\theta\cos\phi)^\top,
\end{equation}

where the angles are recomputed at the decoded pixel center, the observed range and reconstructed world point are

\begin{equation}
\begin{aligned}
\rho &= \frac{d_f}{\max(|r_x|,|r_y|,|r_z|)},\\
\hat w &= R(\rho r)+t.
\end{aligned}
\end{equation}

We reject a candidate if the observed surface is more than 0.05 m closer than the candidate, \(\rho<\lVert w-t\rVert_2-0.05\), or if \(\lVert\hat w-w\rVert_2>0.30\). These checks remove occluded or depth-inconsistent projections.

\textbf{Surface and NavMesh checks.} We backproject both 3\ensuremath{\times}3 and 5\ensuremath{\times}5 neighborhoods around the decoded pixel, wrapping horizontally across the panorama seam. Each neighborhood must have valid depth, a nondegenerate plane fit, a fitted slope no greater than 45\ensuremath{^\circ}, and maximum point-to-plane residual no greater than 0.02 m. We additionally reject depth discontinuities when the largest adjacent 3D edge exceeds the larger of 0.04 m and three times the median adjacent-edge length. This tests local support geometry without requiring semantic floor labels.

Let \(s=\operatorname{snap}_{\mathcal N}(\hat w)\) be the corresponding point on the scene NavMesh. The snap must be finite and satisfy

\begin{equation}
\begin{gathered}
\lVert(\hat w-s)_{XZ}\rVert_2\le0.10,\\
-0.30\le\hat w_y-s_y\le0.08.
\end{gathered}
\end{equation}

The controller target \(q\) is \(\hat w\) when that point is navigable; otherwise it is the snapped point \(s\). This distinction matters because the pixel-arrival criterion below is measured against \(q\), not against the original GT candidate.

If fewer than eight direct candidates survive, we additionally inspect a bounded pixel neighborhood around their route projections, using horizontal offsets \(\{-8,0,8\}\) and vertical offsets \(\{-16,-8,0,8,16\}\). A reconstructed neighbor is considered only if its NavMesh snap is within 0.25 m of the original route candidate. These alternatives undergo the same projection, depth, surface, NavMesh, and execution checks. This refinement helps resolve stair treads when an interpolated NavMesh ramp projects onto a riser or a depth discontinuity.

\subsubsection{Controller execution and four strict acceptance conditions}

Each surviving candidate is tested from a saved simulator state using the pixel-goal controller. A pixel-goal macro-action consists of a sequence of forward and turning primitives; the nominal forward step and turn angle are 0.25 m and 15\ensuremath{^\circ}, respectively. The strict recipe allows at most 80 primitives per macro-action. Let \(p_{i,k}\) be the agent position after primitive \(k\) of macro-action \(i\), \(p_i^{\mathrm{end}}\) its final position, and \(p_T\) the terminal episode position. An accepted complete chain must satisfy all four conditions:

\begin{enumerate}[leftmargin=*,label=\arabic*.]
\item \textbf{Collision-free execution.} Every executed primitive must have a false simulator collision flag:
\begin{equation}
\operatorname{collided}_{i,k}=\mathrm{false}\quad\forall i,k.
\end{equation}
A collision immediately rejects the candidate. This criterion uses the episode's effective Habitat agent and NavMesh configuration.

\item \textbf{Accurate terminal STOP.} After completion of the ordered route, the final position must be within 0.25 m of the canonical GT endpoint in \textbf{3D Euclidean distance}:
\begin{equation}
\lVert p_T-g_M\rVert_2\le0.25.
\end{equation}
A terminal STOP label is emitted only for a complete chain satisfying this condition.

\item \textbf{Pixel-goal arrival.} Each macro-action must finish within 0.20 m of its decoded, navigability-adjusted target in the \textbf{horizontal XZ plane}:
\begin{equation}
\lVert(p_i^{\mathrm{end}}-q_i)_{XZ}\rVert_2\le0.20\quad\forall i.
\end{equation}
This is a metric-space arrival error, not an image-space pixel error. The horizontal metric accommodates small height differences between the visible support surface and the NavMesh.

\item \textbf{3D GT-corridor adherence.} Every recorded primitive position must remain within 0.12 m of the GT polyline:
\begin{equation}
\begin{aligned}
d(p,G) ={}& \min_{0\le j<M}\min_{\lambda\in[0,1]}\\[-0.3em]
&\left\lVert p-\big[(1-\lambda)g_j+\lambda g_{j+1}\big]\right\rVert_2,\\
d(p_{i,k},G) \le{}& 0.12.
\end{aligned}
\end{equation}
The audit also includes each macro-action's starting position. Distance is measured to 3D line segments, not merely to GT vertices or a bird's-eye-view projection, retaining vertical separation on stairs and across floors.

\end{enumerate}
Additional rejection rules remove stalled forward steps (translation below 0.01 m), premature controller termination, and macro-actions with net translation below 0.10 m. A macro-action is also rejected if its horizontal deviation from the straight segment connecting its origin and target exceeds 0.25 m, or its accumulated executed length exceeds 5.05 m. These local checks supplement the global GT-corridor constraint.

\subsubsection{Replay, independent audit, and failure handling}

Failed candidates are discarded, the parent simulator state is restored, and the planner tries ranked alternatives or backtracks. The default search budget is 6,400 candidate trials, with at most 180 pixel-goal decisions in a branch. A prefix that does not reach the canonical endpoint is not accepted as a complete training chain.

After finding a complete chain, we reset to the initial state and replay the selected primitives while capturing fresh decision observations. Each stored integer pixel is decoded again using the fresh depth image; the reconstructed target must agree with the search-time reconstruction within 0.02 m. Replay checks every primitive for collision, requires each macro-action endpoint to agree with its search endpoint within 0.01 m, and rechecks the terminal 0.25 m condition.

A separate artifact audit reconstructs pixel targets from archived depth and camera poses, repeats surface and NavMesh-offset consistency checks, verifies the 0.20 m horizontal arrival errors, and recomputes the 0.12 m corridor distances for all saved primitive positions. It also checks trace/action consistency and requires exactly one terminal STOP. Collision evidence combines search-time and committed-replay checks; the static audit verifies recorded zero-collision results rather than simulating the actions again. In the panoramic implementation, the per-primitive corridor trace audited here is the saved search execution trace; fresh replay separately checks collisions and decision endpoints. Numerical comparisons in the audit allow a \(10^{-6}\) m slack for the principal distance thresholds.

Only complete chains passing replay and artifact validation are admitted. Validation covers recorded primitive states and simulator collision checks under the effective scene configuration; corridor distances are evaluated at those recorded states.

\subsection{Trajectory and instruction statistics}

We compute route length from the dense GT positions recorded along each released trajectory, not from start--goal distance or chords between sparse decision frames. Instruction length is the number of whitespace-separated tokens containing a word character; standalone punctuation is excluded. Table~\ref{tab:dataset-lengths} summarizes both quantities after removing camera-height reuse under the source-specific identity rules.

\begin{table*}[t]
\centering\small
\caption{Ground-truth route length and instruction length by source. Values report mean/median and the 5th--95th percentile range. Instruction counts use the whitespace-based word-count convention.}
\label{tab:dataset-lengths}
\setlength{\tabcolsep}{5pt}
\renewcommand{\arraystretch}{1.06}
\begin{tabular*}{\textwidth}{@{\extracolsep{\fill}}lcccc@{}}
\toprule
\multirow{2}{*}{\textbf{Source}} & \multicolumn{2}{c}{\textbf{GT route length (m)}} & \multicolumn{2}{c}{\textbf{Instruction length (words)}} \\
\cmidrule(lr){2-3}\cmidrule(lr){4-5}
 & \textbf{Mean/median} & \textbf{P5--P95} & \textbf{Mean/median} & \textbf{P5--P95} \\
\midrule
R2R-CE & 9.81/9.17 & 5.41--16.18 & 26.66/25 & 12--48 \\
RxR-CE & 16.24/14.58 & 3.45--34.53 & 126.43/112 & 39--258 \\
Generated HM3D & 11.21/10.25 & 3.75--21.55 & 90.84/91 & 54--126 \\
Generated MP3D & 14.80/13.25 & 3.50--31.52 & 85.46/84 & 50--125 \\
ScaleVLN (HM3D) & 7.40/7.18 & 5.25--10.25 & 22.40/21 & 14--32 \\
\bottomrule
\end{tabular*}
\end{table*}

RxR-CE has the longest median route (14.58\,m) and instruction (112 words), while ScaleVLN has the shortest (7.18\,m and 21 words). Generated HM3D and MP3D instructions are longer than R2R-CE instructions, with median lengths of 91 and 84 words versus 25 words.

\begin{figure*}[t]
\centering
\begin{subfigure}[t]{0.49\textwidth}
  \centering
  \includegraphics[width=\linewidth]{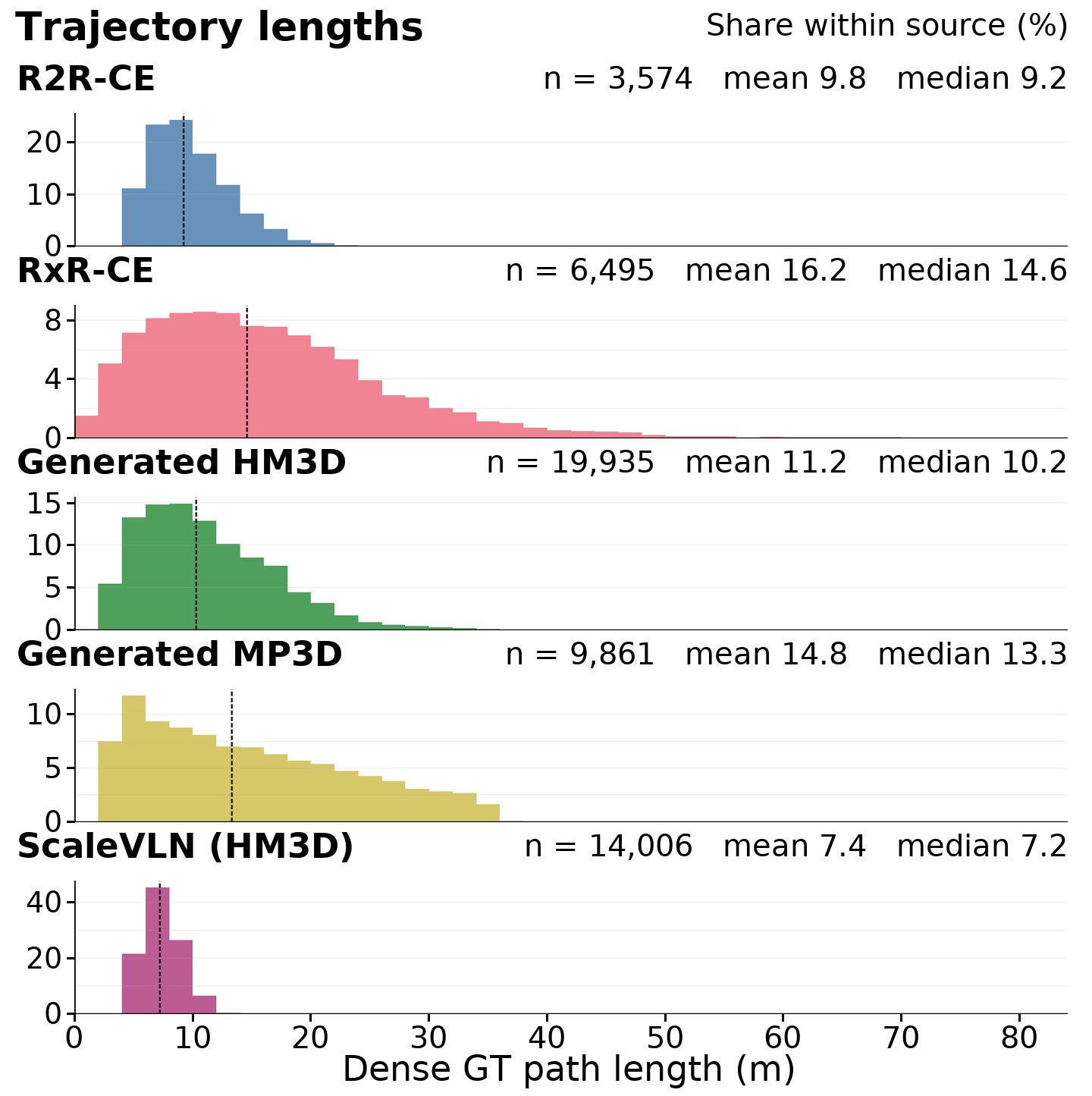}
  \caption{Dense GT route length by source.}
  \label{fig:trajectory-lengths}
\end{subfigure}\hfill
\begin{subfigure}[t]{0.49\textwidth}
  \centering
  \includegraphics[width=\linewidth]{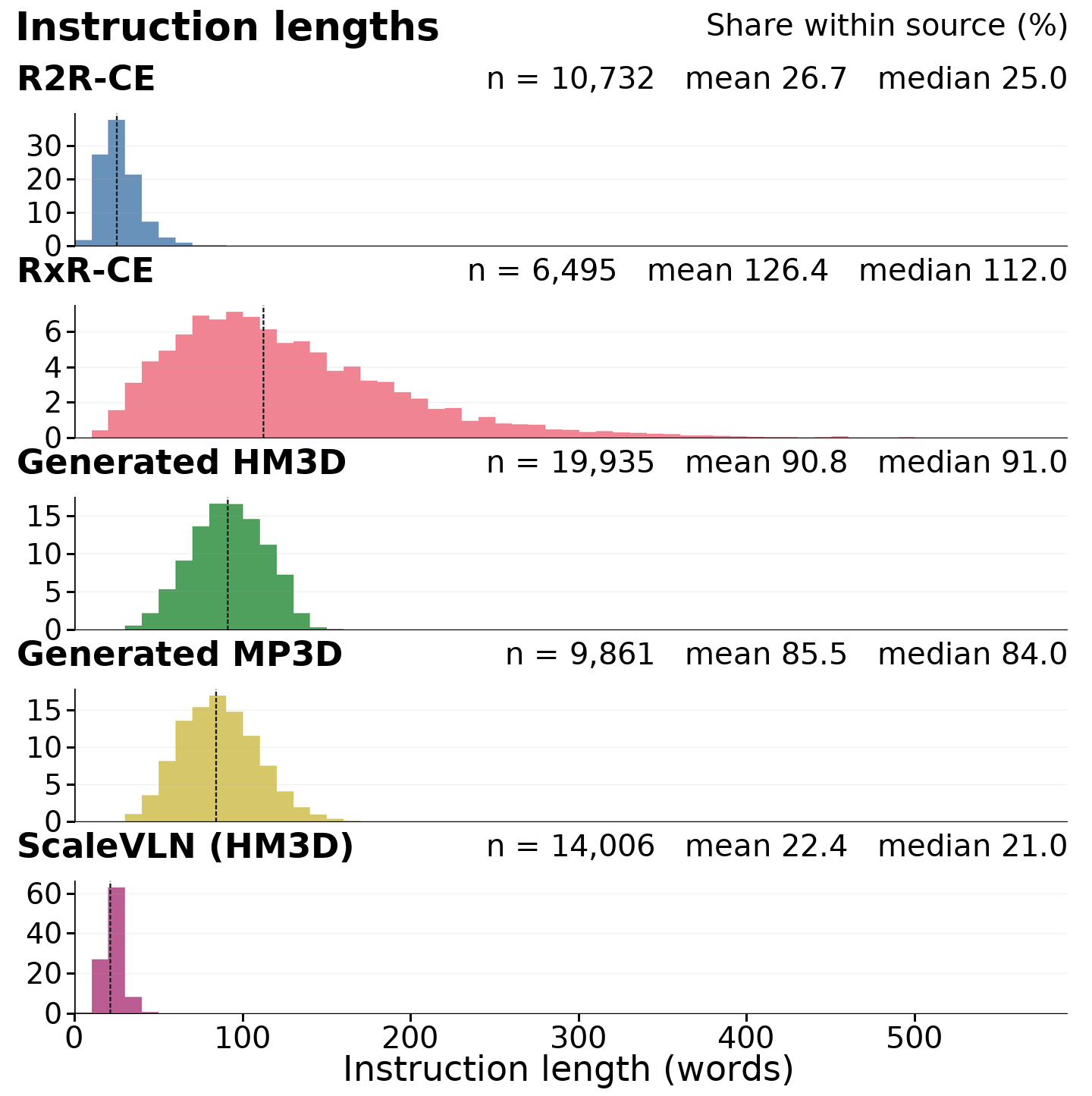}
  \caption{Instruction word counts by source.}
  \label{fig:instruction-lengths}
\end{subfigure}
\caption{Source-wise distributions after removing camera-height reuse. Bins are normalized within each source, and dashed lines mark medians.}
\label{fig:dataset-distributions}
\end{figure*}

\subsection{Scene-split validation}

R2R-CE and RxR-CE use the same 11 held-out scenes, containing 1,839 R2R-CE validation episodes and 11,006 RxR-CE guide-validation episodes across languages. Scenes were matched by underlying scan so that different paths through one scan count as the same scene. Table~\ref{tab:scene-split} shows that none of the training sources overlaps the held-out scenes.

\begin{table}[!htbp]
\centering\small
\caption{Training-scene counts and overlap with the R2R-CE and RxR-CE val-unseen splits.}
\label{tab:scene-split}
\setlength{\tabcolsep}{3pt}
\renewcommand{\arraystretch}{1.04}
\begin{tabularx}{\columnwidth}{@{}Xccc@{}}
\toprule
\textbf{Training source} & \textbf{Scenes} & \textbf{R2R-CE} & \textbf{RxR-CE} \\
\midrule
R2R-CE & 61 & 0 & 0 \\
RxR-CE & 59 & 0 & 0 \\
Generated HM3D & 800 & 0 & 0 \\
Generated MP3D & 61 & 0 & 0 \\
ScaleVLN (HM3D) & 776 & 0 & 0 \\
\bottomrule
\end{tabularx}
\end{table}

All retained R2R-CE and RxR-CE tasks belong to their official training splits. Generated MP3D scenes belong to the R2R-CE training split, and HM3D scenes used for generated tasks or ScaleVLN come from the 800-scene HM3D training split, with no overlap with its 100 validation scenes.

\section{Training Strategy and Infrastructure}
\label{sec:training}

\subsection{Training Pipeline Overview}
The three stages progressively update which navigation decisions receive emphasis. Difficulty annotations initialize supervised learning, execution reveals errors for targeted correction, and online rollouts shift policy updates toward consequential route choices. SFT and execution-grounded correction supervise navigation targets and request labels; online RL optimizes navigation with a separately weighted auxiliary \texttt{CALL} objective. Table~\ref{tab:training-config} summarizes the model initialization, stage-wise configurations, and corresponding evaluation results.

\begin{table*}[t]
\centering\small
\caption{Training configuration and R2R-CE val-unseen results by stage (SR and SPL in percent). Stage~1 counts training pairs before hard-sample replication. Stage~2 counts retained decisions before correction upweighting. Stage~3 counts newly collected rollout decisions per cycle.}
\label{tab:training-config}
\setlength{\tabcolsep}{5pt}
\renewcommand{\arraystretch}{1.08}
\begin{tabularx}{\textwidth}{@{}>{\raggedright\arraybackslash}p{0.18\textwidth}*{3}{>{\raggedright\arraybackslash}X}@{}}
\toprule
& \shortstack{\textbf{Stage 1}\\SFT}
& \shortstack{\textbf{Stage 2}\\Correction}
& \shortstack{\textbf{Stage 3}\\Online RL} \\
\midrule
\rowcolor{xyzblue!8}
\multicolumn{4}{@{}l}{\textbf{Data and Supervision}} \\
\textbf{Initialization} & Qwen3.5-9B (base) & Stage 1 specialist & Stage 2 specialist \\
\textbf{Training pool} & 970,209 instruction--decision pairs & 135,629 visited decisions & \(\sim\!5{,}120\) rollout decisions per cycle \\
\textbf{Learning signal} & Pixel-goal/\texttt{STOP} and \texttt{CALL}; resample hard decisions & Validated actions; 6,618 verified corrections; 8,417 positive \texttt{CALL} labels total & Route-aware navigation updates; auxiliary \texttt{CALL} objective \\
\midrule
\rowcolor{xyzblue!8}
\multicolumn{4}{@{}l}{\textbf{Optimization}} \\
\textbf{Training budget} & 1 epoch; 4,633 updates & 1 Habitat sweep; up to 827 fine-tuning updates & 64 episode configurations \(\times\) 8 trajectories; 4 candidates/state; 20 cycles \\
\textbf{Optimizer} & AdamW; BF16; ZeRO-3; batch 256; LR \(5\times10^{-6}\), linear decay, 3\% warmup & AdamW; BF16; ZeRO-3; batch 256; LR below SFT & LR \(2\times10^{-6}\), constant; ZeRO-2; FP32 accumulation; frozen vision encoder \\
\midrule
\rowcolor{xyzblue!8}
\textbf{R2R-CE val-unseen SR / SPL} & 69.0 / 63.2 & 73.3 / 66.7 & 79.3 / 73.1 \\
\bottomrule
\end{tabularx}
\end{table*}

\subsection{Stage 1: difficulty-guided supervised fine-tuning}

All ground-truth action targets are retained. An instruction-conditioned difficulty label initializes the binary \texttt{CALL} target at each decision, including the initial action and terminal \texttt{STOP}. Difficult decisions receive additional copies in the SFT pool, while non-difficult decisions remain represented. This is sample-level repetition rather than selection of a hard-only subset. If decision \(j\) appears \(m_j\) times in the expanded pool, the sequence objective is
\begin{equation}
\mathcal L_{\mathrm{SFT}}
=
-\frac{\sum_j m_j\log\pi_\theta(y_j^*\mid s_j)}
{\sum_j m_j},
\label{eq:sft}
\end{equation}
where \(s_j\) contains the instruction, current observation, and up to eight past front views, and \(y_j^*\) encodes the GT pixel goal or \texttt{STOP} together with its initial request label. Every copy retains the same action and request target, and the likelihood includes response termination.

\subsection{Stage 2: execution-grounded correction}

The SFT Navigation Policy runs in Habitat for one policy-driven collection pass. We retain visited decisions that pass action and route checks, then identify confirmed correction events from the Trajectory Deviation Score. At each decision, \(Q_t\) contains points sampled every \(0.25\,\mathrm m\) along the remaining GT route, beginning at the furthest progress already reached. The drift of a current or proposed position is its shortest NavMesh distance to \(Q_t\). A correction is triggered by drift of at least \(2\,\mathrm m\) at the current position or proposed goal, two consecutive decisions with unrecovered current drift in \([1,2)\,\mathrm m\), or a five-decision spatial loop. Invalid actions and a \texttt{STOP} at least \(1.5\,\mathrm m\) from the goal also trigger correction.

At the first error in a confirmed event, the verified GT pixel goal replaces the proposal and receives a positive \texttt{CALL} label. Each subsequent recovery step receives a GT navigation target and a negative request label, so the \texttt{CALL} target identifies the correction point rather than every recovery action. The controller tests the GT target from the state where correction is required. Unverifiable targets are discarded, and verified corrections are upsampled before fine-tuning the SFT checkpoint at a lower learning rate. No General-Purpose VLM generates these correction targets.

The reported Habitat sweep retains 135,629 visited decisions. It contains 1,799 retained positive \texttt{CALL} labels and 6,618 positive labels added at verified correction events, for 8,417 positives (6.2\%) in the resulting set.

\subsection{Stage 3: route-aware online reinforcement learning}

Online RL starts from the selected execution-grounded checkpoint. Each of 64 episode configurations produces \(G=8\) trajectories per cycle. At each decision, the policy samples \(M=4\) candidate actions at the same observation, draws one candidate uniformly for execution, and scores all four. The three unexecuted candidates provide a same-state comparison; only the selected candidate produces a successor state and trajectory feedback. Policy weights are synchronized to the vLLM rollout service between update cycles~\cite{kwon2023vllm}.

\subsubsection{Candidate and trajectory feedback}
For a move from position \(x\) toward a projected point \(p\), let \(d_g(x)\) be the simulator goal distance and \(d_{\mathrm{ref}}(x)\) the minimum, over points on the reference route, of the NavMesh distance from \(x\) to that point plus the remaining route length to the goal. With \(z=d_{\mathrm{ref}}(x)-d_{\mathrm{ref}}(p)\), the obstacle-clearance and progress terms are
\begin{equation}
\begin{aligned}
r^{\mathrm{clear}} &= 0.2\min\{1,d_{\mathrm{obs}}(p)\},\\
r^{\mathrm{progress}} &= 0.5[2\sigma(f(z))-1],\\
f(z)&=\begin{cases}z & z\leq3,\\ \max(7-z,0) & z>3.\end{cases}
\end{aligned}
\end{equation}
Here \(d_{\mathrm{obs}}(p)\) is the distance to the nearest obstacle and \(\sigma\) is the logistic function. When \(d_{\mathrm{ref}}(x)<2.5\,\mathrm m\), an additional stopping term \(0.6\,\operatorname{sign}(z)\) favors continued progress toward the goal; it is zero farther away. Missing reference distance gives zero progress credit. A valid \texttt{STOP} receives \(1.2\) when \(d_g<1.5\,\mathrm m\), \(0.6\) when \(1.5\leq d_g<3\,\mathrm m\), and \(-1.2\) when \(d_g\geq3\,\mathrm m\). Inside the 3\,m success region it also receives clearance and progress scores of \(0.2\) and \(0.5\). A well-formed response earns \(0.2\) for output format; a malformed response earns \(-0.2\). A parseable but unprojectable move retains its format score and receives zero for the other terms.

Let \(r_{i,t,k}\) be the sum of these local terms for candidate \(k\). The executed candidate \(k^\star\) receives a centered local advantage and a trajectory contribution:
\begin{equation}
\begin{aligned}
A^{\mathrm{step}}_{i,t}&=r_{i,t,k^\star}-\frac14\sum_{k=1}^{4}r_{i,t,k},\\
A^{\mathrm{traj}}_{i,t}
&=3(S_i-\bar S)
+0.2S_i m_{i,t}(\mathrm{SPL}_i-\overline{\mathrm{SPL}}_{\mathrm{succ}})\\
&\quad+0.3a_{i,t}(R_i-\bar R)-0.3e_{i,t},\\
A_{i,t}&=A^{\mathrm{step}}_{i,t}+A^{\mathrm{traj}}_{i,t}.
\end{aligned}
\end{equation}
Inspired by Group Relative Policy Optimization (GRPO)~\cite{shao2024deepseekmath}, the trajectory-level advantage centers episode outcomes within the rollout group.
\(S_i\) indicates a successful episode ending in a valid \texttt{STOP}; \(R_i\) indicates that the trajectory reaches the 3\,m region. The SPL mean is computed over successful trajectories only. The indicator \(m_{i,t}\) marks a valid move, \(a_{i,t}\) marks moves before the first decision already inside the goal region, and \(e_{i,t}\) marks a move from inside to outside that region. An invalid executed action is capped at \(A_{i,t}\leq-1\).

\subsubsection{Physical-route grouping and decision weights}
Pixel goals are projected through depth and camera pose to world coordinates, checked for surface support and reachability, and mapped to NavMesh shortest paths. For each pair of paths, corresponding points are sampled at equal traveled distances over the full length of the shorter path, at intervals no greater than \(0.25\,\mathrm m\). A pair is compatible when corresponding points remain within \(1\,\mathrm m\) and a direct NavMesh traversal exists in both directions with sliding disabled. Endpoints within \(3\,\mathrm m\) that pass the same bidirectional check receive merge priority. We merge groups only when every cross-group pair is compatible, preventing a short goal before a fork from joining routes through opposite branches.

Let \(V_{i,t}=1\) only when all four candidates are valid panoramic moves, reachable, at least \(0.5\,\mathrm m\) long, and assigned to unambiguous route groups. If \(C_b\) is the set of draws in branch \(b\), repeated draws count separately. The branch frequency \(p_b\), mean local score \(\bar q_b\), and normalized route entropy are
\begin{equation}
\begin{aligned}
p_b&=|C_b|/4,\qquad
\bar q_b=|C_b|^{-1}\sum_{k\in C_b}r_{i,t,k},\\
H^{\mathrm{path}}_{i,t}&=-\frac{\sum_b p_b\ln p_b}{\ln 4}.
\end{aligned}
\label{eq:training-route-entropy}
\end{equation}
Entropy is zero when all candidates imply one route. Coordinate spread along the same corridor therefore does not by itself increase route disagreement.

The quality gap between branches gates this entropy:
\begin{equation}
\begin{aligned}
\Delta q_{i,t}
&=\frac{\sum_{b<c}p_bp_c|\bar q_b-\bar q_c|}
{\sum_{b<c}p_bp_c+10^{-8}},\\
D_{i,t}&=H^{\mathrm{path}}_{i,t}(1-e^{-\Delta q_{i,t}/0.2}).
\end{aligned}
\end{equation}
A decision is eligible for navigation reweighting when its route groups are valid, the executed action is a move, the pre-action goal distance is at least \(5\,\mathrm m\), and the decision precedes first arrival. For eligible decisions \(E_i\), \(u_{i,t}=1+0.5D_{i,t}\) and \(w_{i,t}=u_{i,t}/\operatorname{mean}_{s\in E_i}u_{i,s}\). The eligible weights average one per trajectory; ineligible decisions retain unit weight. If no decision is eligible, all weights remain one. Appendix~\ref{app:route-diagnostics} illustrates route grouping on controlled layouts (Fig.~\ref{fig:route-group-geometry}) and compares the sampled routes across training checkpoints.

\begin{figure*}[!t]
\centering
\includegraphics[width=0.78\textwidth]{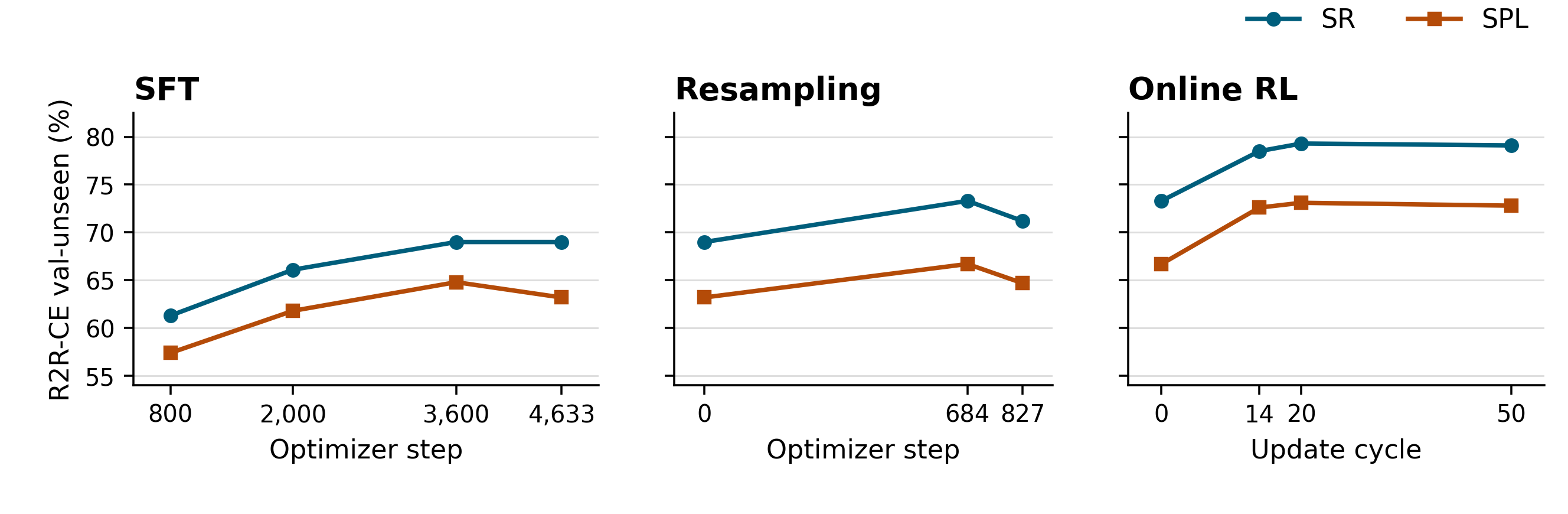}
\caption{Checkpoint performance across SFT, execution-grounded correction, and online RL on 1,839 R2R-CE val-unseen episodes. The selected Stage 2 checkpoint is step 684, and the reported online checkpoint is cycle 20. The curve continues to cycle 50 for diagnostic comparison.}
\label{fig:training-curves}
\end{figure*}

\subsection{Joint Navigation and CALL Objective}
When \(V_{i,t}=1\), the online request target is \(c^*_{i,t}=\mathbf{1}[H^{\mathrm{path}}_{i,t}\geq0.5]\). When route assignment is ambiguous, the \texttt{CALL} loss is masked and the navigation update retains unit route weight. The \texttt{CALL} target can be supervised on either side of the \(5\,\mathrm m\) navigation-reweighting cutoff and after first arrival.

For token \(j\) in the executed response, let \(z_j\) and \(b_j\) be its conditional log probabilities under the training and rollout policies, given the same observation and preceding tokens. With stop-gradient \(\operatorname{sg}\),
\begin{equation}
\rho_j=\exp(z_j-\operatorname{sg}(z_j)),\quad
\gamma_j=\operatorname{sg}(\min\{\exp(z_j-b_j),2\}).
\end{equation}
The surrogate ratio \(\rho_j\) is one in the forward pass and carries the gradient of \(z_j\); its nominal \([0.8,1.2]\) clipping interval is inactive. The rollout correction \(\gamma_j\) weights each token gradient by the training-to-rollout probability ratio, capped at two. With navigation-token mask \(M_j\),
\begin{equation}
\ell_{\mathrm{policy}}(\theta;A_{i,t})
=-\frac{A_{i,t}}{8}\sum_j M_j\gamma_j\rho_j.
\end{equation}
The divisor is eight for every response. The navigation mask covers the pixel coordinates through the final digit; the request ending contributes to the separate \texttt{CALL} likelihood.

For trajectory \(i\) with \(T_i\) decisions, let \(v_i=\min(1,32/T_i)\) and \(Z_{\mathcal P}=\sum_{(i,t)\in\mathcal P}v_i\) over the sampled update pool \(\mathcal P\). The online objective is
\begin{equation}
\begin{aligned}
\mathcal L_{\mathrm{RL}}
&=Z_{\mathcal P}^{-1}
\sum_{(i,t)\in\mathcal P}\Bigl[\\
&\quad v_i\,\operatorname{sg}(w_{i,t})
\ell_{\mathrm{policy}}(\theta;A_{i,t})\\
&\quad+0.02v_i\ell_{\mathrm{KL}}
+0.0005v_i\ell_{\mathrm{STOP}}\\
&\quad+0.0002v_iV_{i,t}\ell_{\mathrm{CALL}}\Bigr].
\end{aligned}
\end{equation}
The \texttt{STOP} target is \(\mathbf{1}[d_g<3\,\mathrm m]\). The route weight scales only the navigation-policy term; it does not scale \texttt{CALL} supervision or change which candidate is executed.

\subsection{Training configuration and checkpoint selection}

The selected SFT checkpoint is step 4,633, with 69.0\% SR and 63.2\% SPL on R2R-CE val-unseen. SFT reaches 61.3\% SR at step 800 and 69.0\% at steps 3,600 and 4,633; SPL changes from 64.8\% at step 3,600 to 63.2\% at step 4,633. The execution-grounded stage starts from the SFT checkpoint, peaks at step 684 with 73.3\% SR and 66.7\% SPL, and continues to step 827, where the metrics fall to 71.2\% and 64.7\%. The online RL ablations use the step-684 checkpoint. The reported Navigation Policy is selected at cycle 20, reaching 79.3\% SR and 73.1\% SPL; cycle 50 is a diagnostic continuation only, at 79.1\% SR and 72.8\% SPL.

\section{Robot Platform and System Deployment}
\label{sec:robot-deployment}

\subsection{AgiBot D1 Edu platform}
The physical platform is an AgiBot D1 Edu quadruped carrying a ZED2 stereo camera and a Livox MID360. The rectified left-camera RGB stream and registered depth are captured at \(1280\times720\). The MID360 provides point clouds and inertial measurements for localization. Onboard compute uses an NVIDIA Jetson Thor T5000 with Ubuntu 24.04 and ROS~2 Jazzy.

\subsection{Visual input and Navigation Policy inference}
The single-front-view Navigation Policy runs onboard in BF16. It takes the current rectified front-camera RGB image at \(512\times512\) pixels and up to eight earlier front views at \(256\times256\) pixels each. At each decision, the policy predicts a pixel goal in the current image or issues \texttt{STOP}.

\subsection{Pixel-goal projection and physical control}
For a pixel goal, the client maps normalized coordinates to the original RGB-D image, reads registered depth, and uses camera calibration to recover a three-dimensional point. It transforms this point to the map frame and submits a waypoint to Nav2. A proportional--derivative controller handles robot turns during waypoint execution. The global planner replans at \(2\,\mathrm{Hz}\), the regulated pure-pursuit controller runs at \(20\,\mathrm{Hz}\), and the desired linear speed is \(0.70\,\mathrm{m/s}\).

This physical projection and Nav2 chain is platform-specific. It is distinct from the shared Habitat waypoint controller used in simulation and does not establish that the Habitat controller was used on the robot.

\subsection{Offline onboard deployment}
Training is conducted in simulation. During the reported robot trials the Navigation Policy runs fully onboard, without external inference services, and the robot is disconnected from external networks. The reported result is a zero-shot deployment of the single-front-view Navigation Policy. General-Purpose VLM assistance is not enabled in the physical-robot experiments.

\setlength{\floatsep}{8pt plus 1pt minus 1pt}
\setlength{\textfloatsep}{11pt plus 2pt minus 2pt}
\setlength{\dbltextfloatsep}{12pt plus 2pt minus 2pt}
\section{Evaluation and Results}
\label{sec:evaluation}

\subsection{Evaluation protocol and metrics}
Simulation evaluation uses Habitat~\cite{savva2019habitat} on R2R-CE and RxR-CE val-unseen. Training scenes are disjoint from both validation splits. We report success rate (SR), success weighted by path length (SPL), oracle success (OS), navigation error (NE), and normalized Dynamic Time Warping (nDTW) where available~\cite{ilharco2019ndtw}. SR measures goal completion, SPL accounts for path efficiency, OS records whether the trajectory reaches the success region, and NE is final distance to the goal. The physical-robot experiment is reported separately in Section~\ref{sec:robot-deployment-results}.

\subsection{Simulation benchmark comparison}
Table~\ref{tab:main_results} reports published comparison metrics, model sizes, and observation modes. P and S denote panoramic and single-view input. The NavBrain-VLN entries distinguish the Navigation Policy from Collaborative Inference. All entries use the stated val-unseen splits. Collaborative Inference uses Astra high and Qwen Omni Flash as its external General-Purpose VLMs.

\begin{table*}[t]
\centering\scriptsize
\caption{Main results on R2R-CE and RxR-CE val-unseen. Success rate (SR), success weighted by path length (SPL), oracle success (OS), and normalized Dynamic Time Warping (nDTW) are percentages. Navigation error (NE) is in meters. P/S denote panoramic/single-view input. Model size refers to the navigation backbone. A dagger marks external VLM assistance at inference. Both Collaborative Inference rows use Astra high. Dashes denote unreported metrics. Bold and underline mark the best and second-best results.}
\label{tab:main_results}
\setlength{\tabcolsep}{2pt}
\renewcommand{\arraystretch}{1.08}
\begin{tabular}{@{}>{\raggedright\arraybackslash}p{0.18\textwidth}
>{\centering\arraybackslash}p{0.065\textwidth}
>{\centering\arraybackslash}p{0.04\textwidth}
>{\centering\arraybackslash}p{0.04\textwidth}
*{8}{>{\centering\arraybackslash}p{0.07\textwidth}}@{}}
\toprule
\multicolumn{1}{c}{\textbf{Method}} & \multicolumn{1}{c}{\textbf{Model size}} & \multicolumn{2}{c}{\textbf{Observation}} & \multicolumn{4}{c}{\textbf{R2R-CE}} & \multicolumn{4}{c}{\textbf{RxR-CE}} \\
\cmidrule(lr){3-4}\cmidrule(lr){5-8}\cmidrule(l){9-12}
 & & P & S & SR$\uparrow$ & SPL$\uparrow$ & OS$\uparrow$ & NE$\downarrow$ & SR$\uparrow$ & SPL$\uparrow$ & nDTW$\uparrow$ & NE$\downarrow$ \\
\midrule
NaVid~\cite{zhang2024navid} & 7B & & \checkmark & 37.4 & 35.9 & 49.1 & 5.47 & 23.8 & 21.2 & --- & 8.41 \\
Uni-NaVid~\cite{zhang2025uninavid} & 7B & & \checkmark & 47.0 & 42.7 & 53.3 & 5.58 & 48.7 & 40.9 & --- & 6.24 \\
NaVILA~\cite{cheng2025navila} & 7B & & \checkmark & 54.0 & 49.0 & 62.5 & 5.22 & 49.3 & 44.0 & 58.8 & 6.77 \\
StreamVLN~\cite{wei2026streamvln} & 7B & & \checkmark & 56.9 & 51.9 & 64.2 & 4.98 & 52.9 & 46.0 & 61.9 & 6.22 \\
NavFoM~\cite{zhang2025navfom} & 7B & & \checkmark & 56.2 & 51.2 & 64.9 & 5.01 & 57.4 & 49.4 & 60.2 & 5.51 \\
JanusVLN~\cite{zeng2026janusvln} & 7B & & \checkmark & 60.5 & 56.8 & 65.2 & 4.78 & 56.2 & 47.5 & 62.1 & 6.06 \\
CorrectNav~\cite{yu2026correctnav} & 7B & & \checkmark & 65.1 & 62.3 & 67.5 & 4.24 & 69.3 & 63.3 & 75.2 & 4.09 \\
DualVLN~\cite{wei2025dualvln} & 7B & & \checkmark & 64.3 & 58.5 & 70.7 & 4.05 & 61.4 & 51.8 & 70.0 & 4.58 \\
FutureNav~\cite{zhang2026futurenav} & 8B & & \checkmark & 64.3 & 60.3 & 69.2 & 4.29 & 63.9 & 54.8 & 69.1 & 4.26 \\
OmniNav~\cite{xue2026omninav} & 3B & \checkmark & & 69.5 & 66.1 & 74.6 & 3.74 & 73.6 & 62.0 & --- & 3.77 \\
SEDualVLN$^{\dagger}$~\cite{huang2026sedualvln} & 7B & & \checkmark & 67.3 & 62.5 & 73.7 & 3.75 & 63.9 & 52.4 & 72.8 & 4.12 \\
Qwen-RobotNav~\cite{qwen2026robotnav} & 8B & & \checkmark & 65.7 & 59.6 & 72.7 & 4.36 & 73.4 & 63.5 & 69.9 & 4.16 \\
Qwen-RobotNav~\cite{qwen2026robotnav} & 8B & \checkmark & & 72.1 & 66.6 & 78.5 & 3.53 & 76.5 & 65.7 & 72.5 & 3.58 \\
Efficient-VLN~\cite{zheng2025efficientvln} & 8B & & \checkmark & 73.2 & 65.0 & 78.2 & 3.29 & 75.6 & 60.0 & --- & 3.18 \\
LightNav-0~\cite{lightorigins2026lightnav} & 4B & & \checkmark & 68.5 & 62.8 & 73.7 & 3.91 & 73.6 & 64.5 & 67.4 & 3.66 \\
SimpleVLN~\cite{hong2026simplevln} & 9B & & \checkmark & 76.7 & 72.6 & 84.1 & 2.63 & 80.1 & 69.9 & \underline{79.8} & 2.51 \\
Robostral Navigate~\cite{majumdar2026robostral} & 8B & & \checkmark & 77.4 & \underline{74.2} & 81.3 & 3.20 & 75.1 & 68.7 & --- & 3.47 \\
\midrule
\rowcolor{xyzpale}
\multicolumn{12}{@{}l}{\textbf{Ours}} \\
\rowcolor{xyzpale}
Navigation Policy Only & 9B & & \checkmark & 76.5 & 67.0 & 83.0 & 2.82 & 78.7 & 61.0 & 73.6 & 2.60 \\
\rowcolor{xyzpale}
Navigation Policy Only & 9B & \checkmark & & 79.3 & 73.1 & 83.9 & 2.50 & \underline{83.8} & \textbf{75.9} & \underline{79.8} & \underline{2.08} \\
\rowcolor{xyzpale}
Collaborative Inference$^{\dagger}$ & 9B & & \checkmark & \underline{79.5} & 69.8 & \underline{85.1} & \underline{1.94} & 82.2 & 63.5 & 75.9 & 2.14 \\
\rowcolor{xyzpale}
Collaborative Inference$^{\dagger}$ & 9B & \checkmark & & \textbf{82.5} & \textbf{75.9} & \textbf{86.4} & \textbf{1.55} & \textbf{87.7} & \underline{74.7} & \textbf{81.2} & \textbf{1.65} \\
\bottomrule
\end{tabular}
\end{table*}

\begin{table}[!tbp]
\centering\small
\caption{Collaborative Inference and random-request baselines on R2R-CE val-unseen with Astra high and Qwen Omni Flash. The Navigation Policy uses panoramic input. SR, SPL, and OS are percentages. NE is in meters and time is mean seconds per episode.}
\label{tab:collaboration-runtime}
\setlength{\tabcolsep}{3pt}
\renewcommand{\arraystretch}{1.04}
\begin{tabularx}{\columnwidth}{@{}>{\raggedright\arraybackslash}Xccccc@{}}
\toprule
\textbf{Configuration} & \textbf{SR} & \textbf{SPL} & \textbf{OS} & \textbf{NE} & \textbf{Time} \\
\midrule
Navigation Policy & 79.3 & 73.1 & 83.9 & 2.50 & \textbf{65.0} \\
Standalone Qwen Omni Flash & 53.0 & 38.6 & 67.0 & 5.20 & 363.1 \\
Standalone Astra high & 77.0 & 66.4 & 84.0 & 3.38 & 125.9 \\
Random CALL + Qwen Omni Flash & 76.9 & 69.1 & 82.2 & 2.78 & 106.8 \\
Random CALL + Astra high & 78.8 & 71.6 & 83.3 & 2.56 & 85.5 \\
Collaborative + Qwen Omni Flash & \underline{81.3} & \underline{74.4} & \underline{85.2} & \underline{1.95} & 102.4 \\
\rowcolor{xyzpale}
Collaborative + Astra high & \textbf{82.5} & \textbf{75.9} & \textbf{86.4} & \textbf{1.55} & \underline{83.0} \\
\bottomrule
\end{tabularx}
\end{table}

The learned gate issues \texttt{CALL} on 22\% of Navigation Policy decisions; the denominator includes \texttt{STOP} decisions. The random-request baseline uses a 25\% trigger probability. In a separate Astra high diagnostic run, 2,651 initial requests with valid replies yielded 2,301 \texttt{KEEP} responses (86.8\%) and 350 \texttt{INTERVENE} responses (13.2\%). Of those interventions, 343 used one high-level decision and seven used two, for a mean of 1.02 attempted decisions. The intervention horizon is at most three high-level pixel-goal decisions, including the first correction.
\begin{table}[!tbp]
\centering\small
\caption{General-Purpose VLM usage per episode in the separate 100-episode R2R-CE profile. The external models are Astra high and Qwen Omni Flash.}
\label{tab:api-usage}
\setlength{\tabcolsep}{3pt}
\renewcommand{\arraystretch}{1.04}
\begin{tabularx}{\columnwidth}{@{}Xccc@{}}
\toprule
\textbf{Measure} & \textbf{Policy only} & \shortstack{\textbf{Astra}\\\textbf{high}} & \shortstack{\textbf{Qwen Omni}\\\textbf{Flash}} \\
\midrule
Physical API requests & 0 & 2.01 & 1.48 \\
Input tokens & 0 & 16,620.3 & 8,964.2 \\
Output tokens & 0 & 626.3 & 6,180.7 \\
\bottomrule
\end{tabularx}
\end{table}
\subsection{Self-Evolving Learning results}
\label{sec:stage-results}

Table~\ref{tab:stage-wise} compares uniform training, fixed initial difficulty priorities, and the full execution-feedback-driven procedure. Initial difficulty repetition improves SFT SR from 67.8\% to 69.0\%. After simulator correction and online RL, fixed priorities finish at 70.3\%, below uniform training at 75.8\%. The complete procedure reaches 79.3\% SR.

\begin{table}[!tbp]
\centering\small
\caption{Stage-wise success rate on R2R-CE val-unseen. SR is in percent.}
\label{tab:stage-wise}
\setlength{\tabcolsep}{3pt}
\renewcommand{\arraystretch}{1.04}
\begin{tabularx}{\columnwidth}{@{}Xccc@{}}
\toprule
\textbf{Stage} & \textbf{Uniform} & \textbf{Fixed prior} & \textbf{Self-Evolving} \\
\midrule
SFT & 67.8 & 69.0 & 69.0 \\
Execution-grounded resampling & 71.6 & 67.6 & 73.3 \\
Online RL & 75.8 & 70.3 & 79.3 \\
\bottomrule
\end{tabularx}
\end{table}

\begin{figure}[!t]
\centering
\includegraphics[width=\columnwidth]{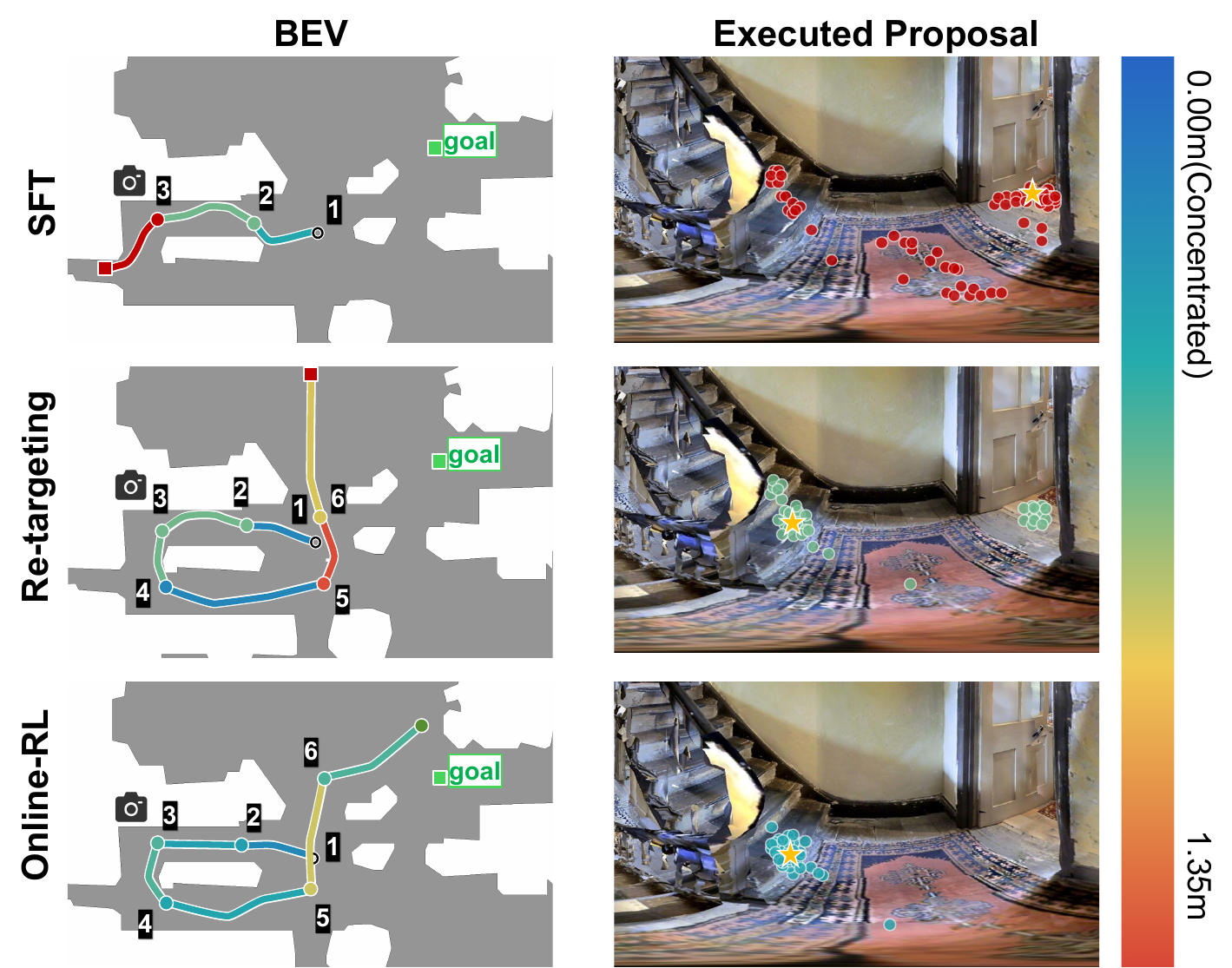}
\caption{Behavior across the training stages. The left panels show executed bird's-eye-view trajectories. The right panels show 100 candidate pixel goals at the selected decision, with a star marking the executed proposal. Colors encode RMS dispersion of projected goals in the horizontal \(X\)--\(Z\) plane, in meters.}
\label{fig:training-behavior}
\end{figure}

Table~\ref{tab:online-rl-ablation} compares image-space and physical-route disagreement during Stage~3. Figure~\ref{fig:training-behavior} shows the executed trajectories and sampled goals across checkpoints. All variants start from the same Stage~2 checkpoint and use a matched 20-cycle RL budget. The full quality-gated route weighting reaches 79.3\% SR, compared with 76.3\% for uniform RL and 77.2\% for physical route entropy alone.

\begin{table*}[!t]
  \centering
  \small
  \caption{Real-robot success rate (\%) by task. Each task has five trials per policy. Task descriptions are shortened from the evaluated instructions.}
  \label{tab:robot-task-results}
  \setlength{\tabcolsep}{4pt}
  \renewcommand{\arraystretch}{1.04}
  \begin{tabularx}{\textwidth}{@{}ll>{\raggedright\arraybackslash}Xccc@{}}
    \toprule
    \textbf{Task} & \textbf{Level} & \textbf{Instruction summary} &
    \textbf{InternVLA-N1-System2} & \textbf{LightNav-0} & \textbf{NavBrain-VLN} \\
    \midrule
    T01 & Easy & Turn left at the next intersection and stop by a potted plant. & 20 & 60 & 100 \\
    T02 & Easy & Turn right at the next intersection and stop by a trash can. & 100 & 0 & 100 \\
    T04 & Medium & Pass through a door and hall, turn right, and stop near a bucket. & 80 & 0 & 100 \\
    T05 & Medium & Pass clothes racks and the right side of a red table; stop by a dispenser. & 60 & 40 & 100 \\
    T03 & Hard & Turn around and follow the route back toward an elevator lobby and green plant. & 0 & 0 & 40 \\
    T06 & Very hard & Navigate several rooms and turns, ending at three white pots. & 20 & 0 & 80 \\
    \midrule
    Overall & --- & 30 trials per policy & 46.7 & 16.7 & 86.7 \\
    \bottomrule
  \end{tabularx}
\end{table*}

\begin{table}[!t]
\centering\small
\caption{Stage~3 online decision-prioritization ablation on R2R-CE val-unseen. All variants use the same Stage~2 checkpoint and a matched 20-cycle budget. SR, SPL, and OS are in percent, NE is in meters. Bold and underline denote best and second best.}
\label{tab:online-rl-ablation}
\setlength{\tabcolsep}{3pt}
\renewcommand{\arraystretch}{1.04}
\begin{tabularx}{\columnwidth}{@{}Xcccc@{}}
\toprule
\textbf{Strategy} & \textbf{SR} & \textbf{SPL} & \textbf{OS} & \textbf{NE} \\
\midrule
Uniform RL & 76.3 & 68.9 & 81.2 & 2.94 \\
Pixel disagreement & 75.2 & 68.5 & 80.4 & 2.75 \\
Physical route entropy & \underline{77.2} & \underline{70.6} & \underline{82.1} & \underline{2.68} \\
Full quality-gated weighting & \textbf{79.3} & \textbf{73.1} & \textbf{83.9} & \textbf{2.50} \\
\bottomrule
\end{tabularx}
\end{table}

\subsection{Collaborative Inference in simulation}
Table~\ref{tab:main_results} reports the R2R-CE and RxR-CE outcomes for panoramic and single-view configurations. On R2R-CE, Collaborative Inference increases panoramic Navigation Policy SR from 79.3\% to 82.5\%. On RxR-CE, panoramic SR increases from 83.8\% to 87.7\%. These results are from Habitat simulation. They do not measure General-Purpose VLM assistance on a physical robot.

Table~\ref{tab:collaboration-runtime} reports the R2R-CE runtime and navigation outcomes. With Astra high, Collaborative Inference improves SR from 79.3\% to 82.5\% and averages 83.0\,s per episode. With Qwen Omni Flash, it reaches 81.3\% SR at 102.4\,s. The Navigation Policy alone remains the fastest at 65.0\,s, while the assisted modes take less time than their corresponding standalone VLM baselines.

The separate 100-episode usage profile records 2.01 physical API requests, 16,620.3 input tokens, and 626.3 output tokens per episode for Astra high. Qwen Omni Flash records 1.48 requests, 8,964.2 input tokens, and 6,180.7 output tokens. These averages include unsuccessful episodes and episodes with zero requests; token totals come from provider usage receipts.

Two recorded episodes illustrate how the request outcomes interact with execution. In episode 1376, the General-Purpose VLM first returns \texttt{KEEP} for a cached panoramic proposal, which reaches its waypoint after nine native actions and 1.27\,m of travel. At a later request, it replaces a proposal with FRONT pixel goal \([540,700]\) and sets a one-decision horizon. After six native actions and 1.00\,m of travel, control returns to the Navigation Policy, which issues \texttt{STOP}. The episode succeeds with NE \(1.71\,\mathrm m\), SPL \(100.0\%\), and a wall time of 47.1\,s. The corresponding current views are shown in Appendix~\ref{app:qualitative}, Fig.~\ref{fig:supp_e2_keep}.

In episode 1532, the General-Purpose VLM selects a two-decision intervention after earlier one-decision attempts fail to complete the transition. The first correction reaches a waypoint in 13 native actions and 0.75\,m; a fresh observation then supports a second correction in seven actions and 1.13\,m. After the fixed horizon ends, the Navigation Policy makes a new panoramic decision and issues \texttt{STOP}. The episode succeeds with NE \(0.31\,\mathrm m\), SPL \(52.9\%\), and a wall time of 172.5\,s. The correction views are shown in Appendix~\ref{app:qualitative}, Fig.~\ref{fig:supp_e2_intervene}.

\subsection{Real-world robot evaluation}
\label{sec:robot-deployment-results}
Each of the three policies runs five trials on each of six fixed English tasks spanning four difficulty levels (30 trials per policy, 90 in total). All inference runs onboard the same AgiBot D1 Edu with the robot disconnected from external networks throughout each trial. The policies share the sensor suite and send velocity commands through the same chassis interface. Table~\ref{tab:robot-task-results} reports per-task success. NavBrain-VLN uses its single-front-view Navigation Policy, trained only in simulation and deployed without General-Purpose VLM assistance.

\onecolumn
\begin{multicols}{2}
The single-front-view Navigation Policy succeeds in 26 of 30 trials, compared with 14 for InternVLA-N1-System2 and five for LightNav-0. It succeeds in all 20 trials on the four Easy and Medium tasks, two of five T03 trials, and four of five T06 trials. The results show that the single-view Navigation Policy and its controller execute the tested instructions on this platform. They do not establish generalization across a broad range of buildings, robots, or task distributions.

\subsection{Trajectory Examples}

Representative physical-robot runs on T02, T05, and T06 are shown in Appendix~\ref{app:qualitative}, Fig.~\ref{fig:robot-field-examples}. The sequences illustrate landmark-following behavior, including passing the red table on T05 and approaching the target pots on T06.

The top-down trajectories for T06 appear in Appendix~\ref{app:qualitative}, Fig.~\ref{fig:robot-t06-details}. The Navigation Policy succeeds in four of five trials. In one successful trial, the white pots appear in view by decision 13, and the policy issues \texttt{STOP} at decision 15, 1.4\,m from the goal.

\section{Conclusion and Future Directions}
\label{sec:conclusion}

\subsection{Summary}
NavBrain-VLN combines a multi-source data infrastructure, training-time self-evolution driven by execution evidence, and inference-time assistance that is requested by the Navigation Policy. The report preserves separate evidence for each operating mode. In simulation, the panoramic Navigation Policy reaches 79.3\% SR on R2R-CE and 83.8\% on RxR-CE. Collaborative Inference reaches 82.5\% and 87.7\% SR on the respective benchmarks. The independent single-front-view Navigation Policy succeeds in 26 of 30 physical-robot trials.

\subsection{Future directions}
Further work can expand physical-robot evaluation across environments and tasks, improve request timing and arrival recognition, and evaluate bounded General-Purpose VLM intervention on physical platforms. Any such extensions require separate experimental validation.

\begingroup
\small
\renewcommand{\bibfont}{\fontsize{9}{10.6}\selectfont}
\setlength{\bibsep}{1pt plus 0.4pt minus 0.2pt}
\bibliographystyle{ieeenat_fullname}
\bibliography{main,related_work}
\endgroup
\end{multicols}

\appendix
\setcounter{figure}{0}
\renewcommand{\thefigure}{S\arabic{figure}}
\setcounter{table}{0}
\renewcommand{\thetable}{S\arabic{table}}
\renewcommand{\theHequation}{supp.\arabic{equation}}

\Needspace{11\baselineskip}
\phantomsection
\addcontentsline{toc}{part}{Appendix}
{\noindent\LARGE\sffamily\bfseries\color{xyzblue}Appendix\par}

\section{Contributors}
\label{app:contributors}
\begingroup
\hypersetup{linkcolor=xyztext}
\renewcommand{\thefootnote}{\fnsymbol{footnote}}
\renewcommand{\arraystretch}{1.15}
\noindent
\begin{tabularx}{\linewidth}{@{}X@{\hspace{2em}}X@{\hspace{2em}}X@{}}
\multicolumn{1}{@{}l@{\hspace{2em}}}{%
  \sffamily\bfseries\color{xyzblue}Core Contributors} &
\multicolumn{2}{@{}l@{}}{%
  \sffamily\bfseries\color{xyzblue}Contributors} \\[4pt]
\textcolor{black}{\textbullet}\enspace Yunjie Wang &
\textcolor{black}{\textbullet}\enspace Zhiyang Zhang &
\textcolor{black}{\textbullet}\enspace Yadong Wang \\[4pt]
\textcolor{black}{\textbullet}\enspace Jiahui Yang &
\textcolor{black}{\textbullet}\enspace Tingde Liu &
\textcolor{black}{\textbullet}\enspace Haiguang Yang \\[4pt]
\textcolor{black}{\textbullet}\enspace Jinglong Wang &
\textcolor{black}{\textbullet}\enspace Yanhao Zhang &
\textcolor{black}{\textbullet}\enspace Ronghui Zhang \\[4pt]
\textcolor{black}{\textbullet}\enspace Jiawei He\footnotemark[2] &
\textcolor{black}{\textbullet}\enspace Cong Ma &
\textcolor{black}{\textbullet}\enspace Dong Liu\\

\end{tabularx}
\footnotetext[2]{Project Lead}
\footnotetext{Team Email:
  \href{mailto:navbrain@xyz-eai.com}{navbrain@xyz-eai.com}}
\endgroup

\section{Supplementary Analyses and Visualizations}
\label{app:qualitative}

\subsection{Request Context}
\begin{figure}[!htbp]
\centering
\includegraphics[width=\textwidth]{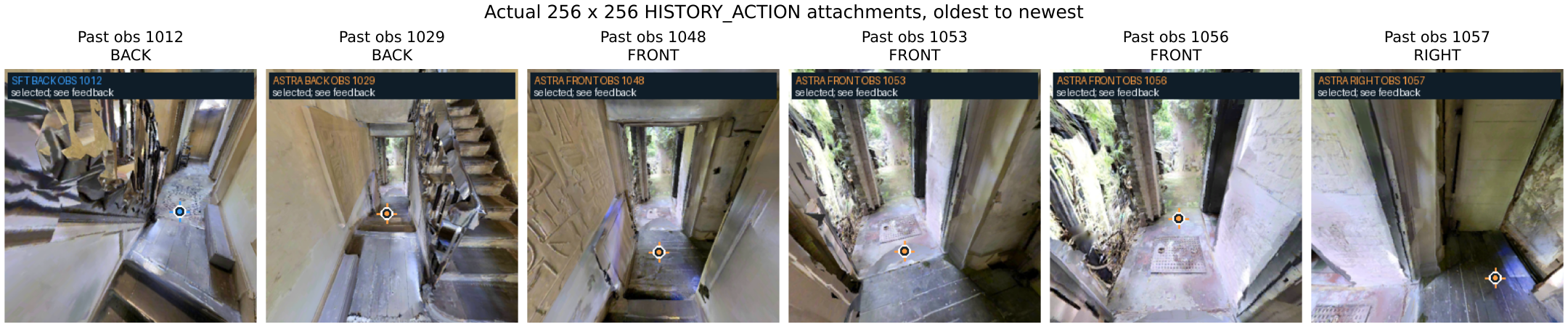}
\caption{Sampled and annotated observation history supplied with a request for review. Markers identify the views, cached proposal, and execution status used by the interface.}
\label{fig:supp_c_history}
\end{figure}

The General-Purpose VLM receives synchronized current views together with sampled visual history, the cached Navigation Policy proposal, and recent execution feedback. Each history item remains associated with its source observation and view, keeping pixel coordinates grounded in the image where they were produced. Figure~\ref{fig:supp_c_history} shows the history supplied before the second corrective decision on a staircase route. Attachments are ordered from oldest to newest, and markers and status badges distinguish specialist proposals, generalist targets, and execution outcomes.

\subsection{Self-Evolving Learning}
\label{app:route-diagnostics}
\begin{figure}[!ht]
\centering
\includegraphics[width=0.75\linewidth]{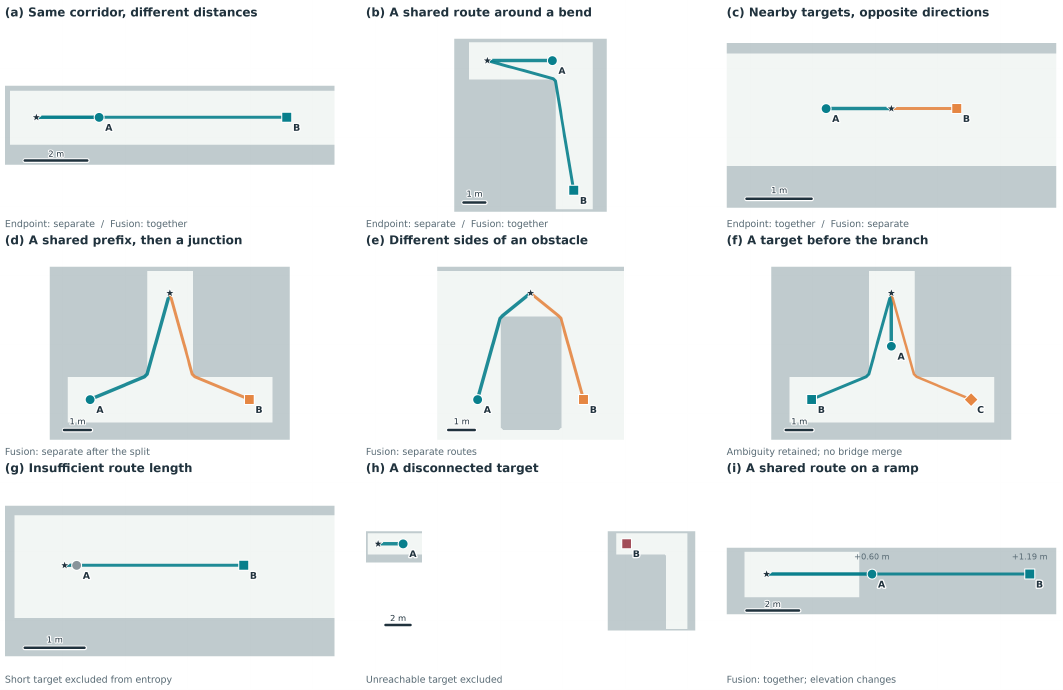}
\caption{\textbf{Physical-route grouping on nine controlled layouts.} Stars mark starts, letters mark hand-placed goals, and colors identify route groups. Targets share a route in the corridor (a), bend (b), and ramp (i). Opposite headings (c), a late fork (d), and paths around an obstacle (e) produce separate groups. The goal before the fork (f) is compatible with either branch. The short path (g) and unreachable target (h) are excluded.}
\label{fig:route-group-geometry}
\end{figure}

Figure~\ref{fig:route-group-geometry} illustrates the grouping rule with hand-placed goals. Near and far goals along one corridor share a route. At a fork, a goal before the split can match either branch, while paths beyond the split form distinct groups.

\begin{figure}[!htbp]
\centering
\includegraphics[width=\textwidth]{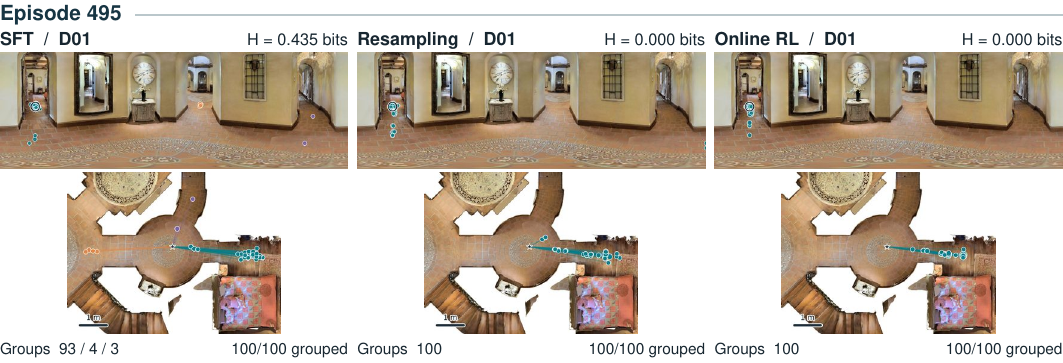}\par
\includegraphics[width=\textwidth]{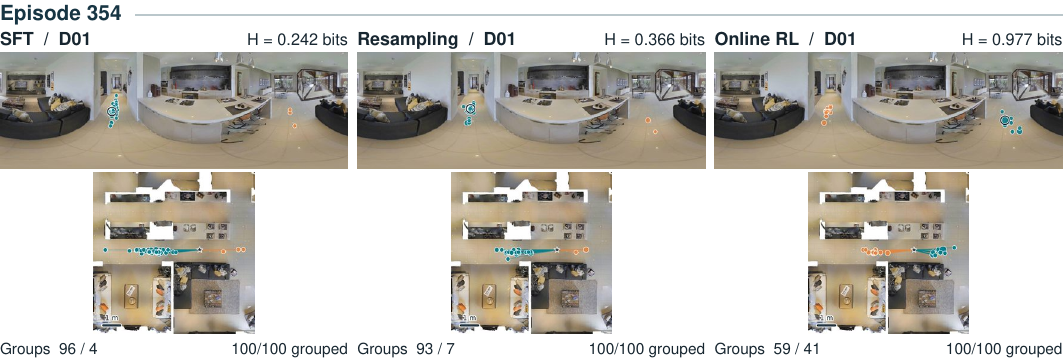}\par
\includegraphics[width=\textwidth]{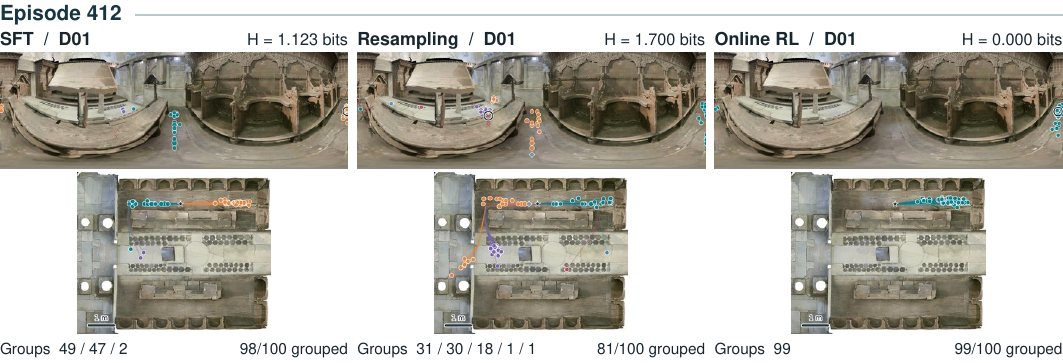}
\caption{\textbf{Route proposals at the first decision.} Each row shows one episode. Columns show SFT, execution-grounded correction, and online RL. Online RL denotes the selected Navigation Policy checkpoint at cycle~20. In each panel, the panorama shows sampled pixel goals and a black ring marks the executed pixel goal. The bird's-eye view shows candidate shortest paths projected onto the horizontal plane at the decision's floor height. Colors identify route groups within each panel. Counts give the number and fraction of all 100 draws assigned to each group.}
\label{fig:supp_route_entropy}
\end{figure}

\begin{figure}[!htbp]
\centering
\includegraphics[width=\textwidth]{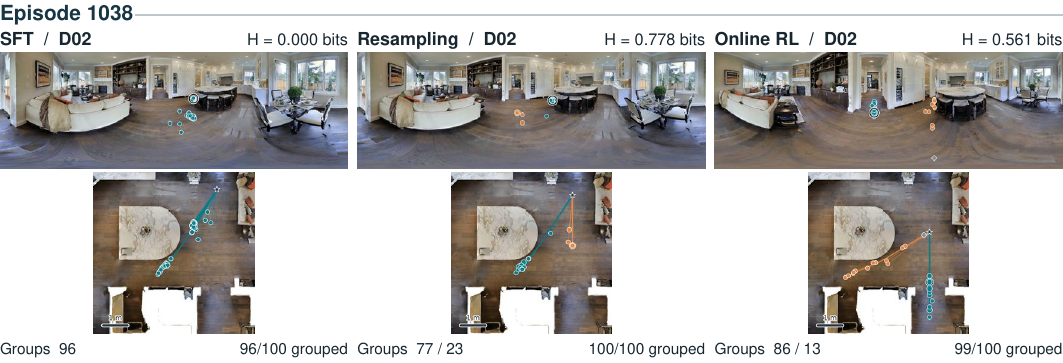}\par
\includegraphics[width=\textwidth]{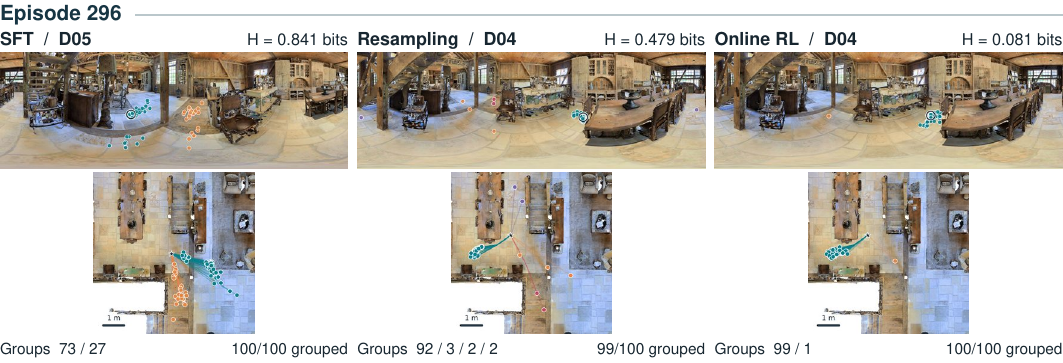}\par
\includegraphics[width=\textwidth]{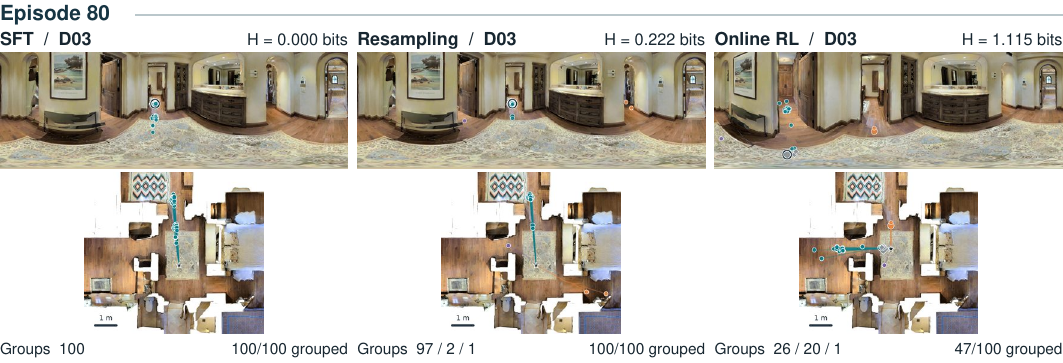}
\caption{\textbf{Route proposals along the checkpoints' own trajectories.} The three columns use the same SFT, execution-grounded correction, and online RL checkpoints as \cref{fig:supp_route_entropy}. D01 denotes the first decision. Each panel uses the pose and history reached by that checkpoint at the indicated decision. Episode~296 pairs the fifth SFT decision with the fourth Resampling and Online RL decisions. The panorama, bird's-eye view, colors, and counts follow \cref{fig:supp_route_entropy}. In episode~80, 53 Online RL proposals fall below the $0.5$\,m minimum path length. The other 47 split into groups of 26, 20, and 1, yielding $1.115$ bits.}
\label{fig:supp_route_junction}
\end{figure}

We apply the same rule to policy outputs from each checkpoint. For each selected observation, we sample 100 outputs at temperature $0.7$, project the candidate goals onto the navigation mesh, and group the resulting paths. Figures~\ref{fig:supp_route_entropy} and~\ref{fig:supp_route_junction} report Shannon entropy \(H=-\sum_b p_b\log_2 p_b\) in bits, where \(p_b\) is the fraction of grouped samples in branch \(b\). Stage~3 training uses four candidates per state and the normalized entropy in Eq.~\eqref{eq:training-route-entropy}. Figure~\ref{fig:supp_route_entropy} compares checkpoints at the first decision of each episode, giving them a matched starting state.

In one episode, the route-group counts change from $96/4$ under SFT to $93/7$ after execution-grounded correction and $59/41$ under online RL. Other examples show pixel goals spread across the panorama while following a single physical route. The visualization therefore distinguishes coordinate-level variation from disagreement over which passage to take.

The complementary examples in Figure~\ref{fig:supp_route_junction} follow each checkpoint's own trajectory. Later observations can differ because each policy reaches a different pose and history. Episode~296 pairs SFT decision~5 with decision~4 from the other two checkpoints. In episode~80, 53 online-RL proposals fall below the $0.5$\,m minimum path length; the remaining 47 split into groups of 26, 20, and 1.

\subsection{Collaborative Inference}
\begin{figure}[!htbp]
\centering
\includegraphics[width=\textwidth]{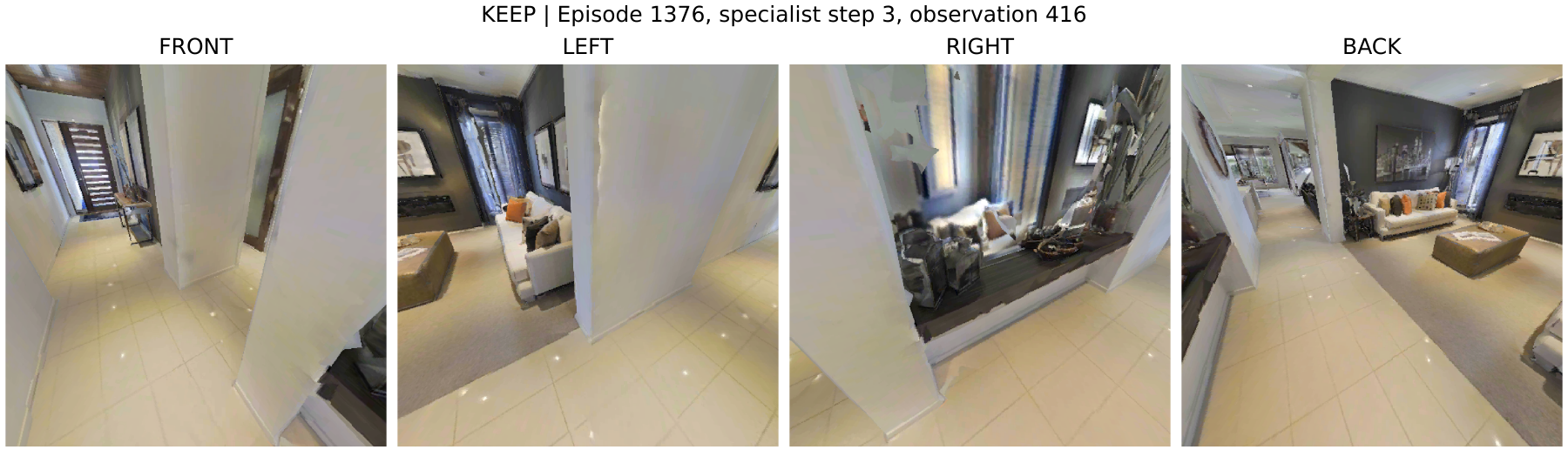}\\[2pt]
\includegraphics[width=\textwidth]{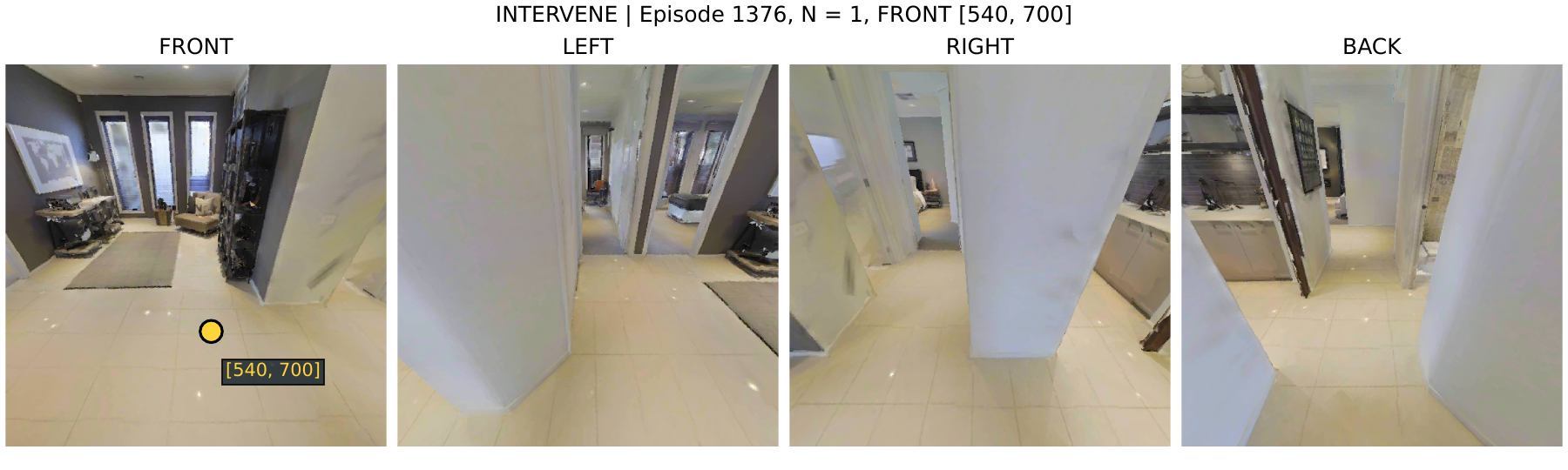}
\caption{Episode 1376. Top: current views for \texttt{KEEP} at observation 416; the cached panoramic proposal is preserved. Bottom: \texttt{INTERVENE} at observation 438; the yellow marker shows FRONT $[540,700]$. Markers on current views are publication annotations.}
\label{fig:supp_e2_keep}
\end{figure}

Episode~1376 illustrates both request outcomes. At specialist decision~S3, the Navigation Policy requests assessment of panoramic proposal $P[564,630]$. The General-Purpose VLM returns \texttt{KEEP}, and the cached proposal executes for nine native actions and 1.27\,m, reaching its waypoint. At decision~S5, it requests assistance again. The generalist selects FRONT $[540,700]$ with a one-decision horizon. After six native actions and 1.00\,m, control returns to the Navigation Policy, which issues \texttt{STOP} on its next decision. The episode succeeds with NE 1.71\,m and SPL 100.0\%; it takes 47.1\,s and contains two generalist assessments (Figure~\ref{fig:supp_e2_keep}).

\begin{figure}[!htbp]
\centering
\includegraphics[width=\textwidth]{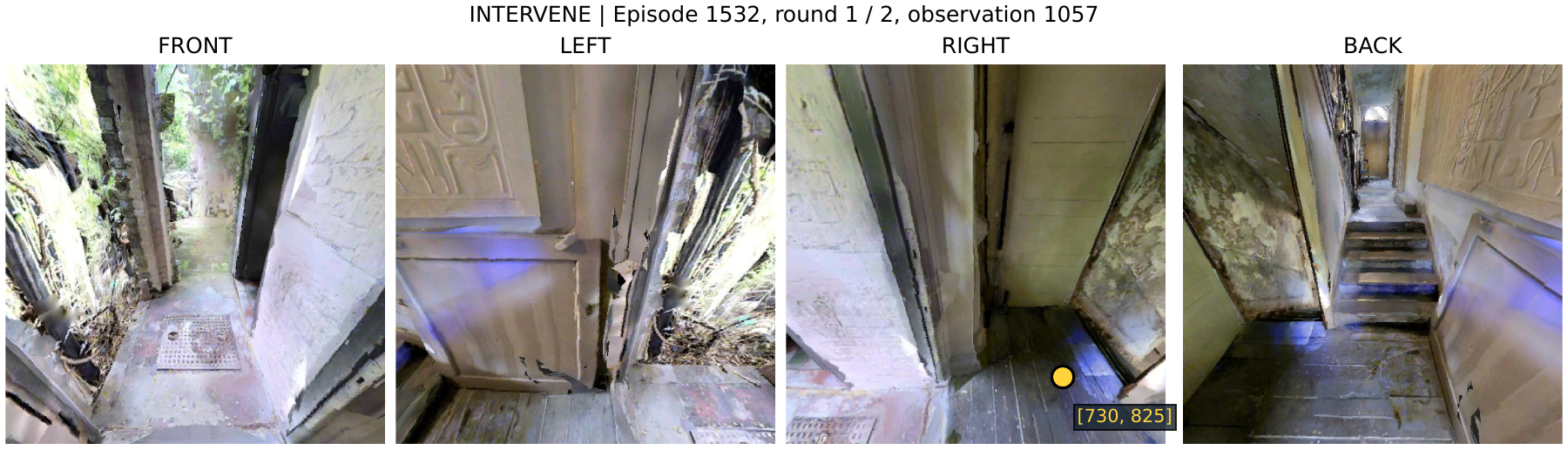}\\[2pt]
\includegraphics[width=\textwidth]{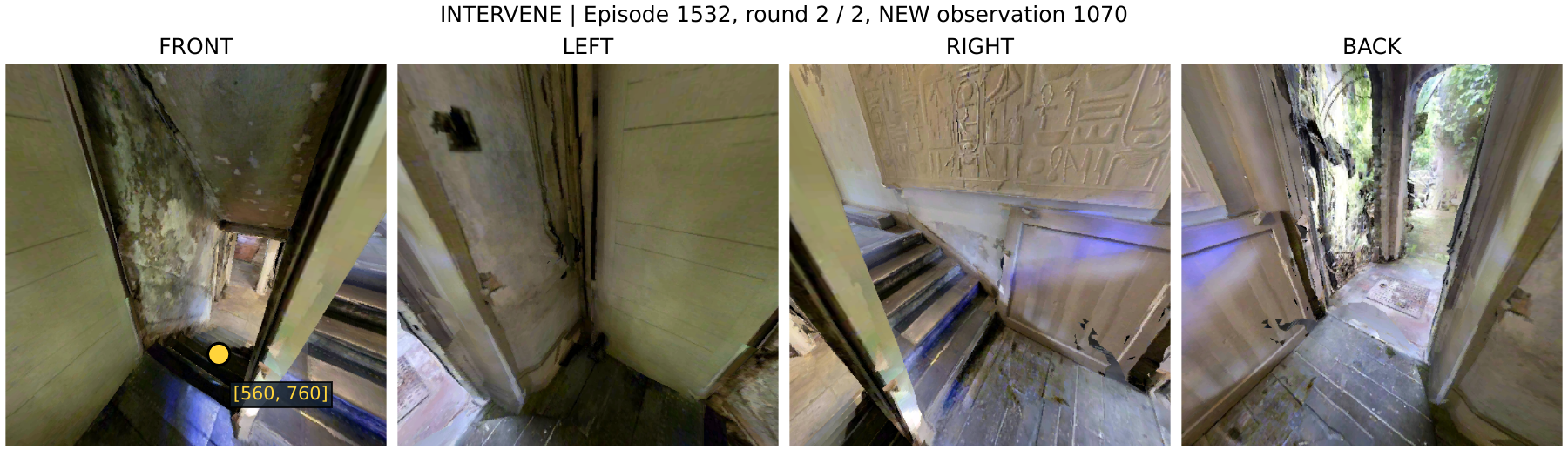}
\caption{Episode 1532, the two-decision intervention. Top: RIGHT $[730,825]$ at observation 1057. Bottom: FRONT $[560,760]$ at fresh observation 1070. Each decision is grounded in its own current views; the first decision fixes the horizon at $N_t=2$.}
\label{fig:supp_e2_intervene}
\end{figure}

Episode~1532 shows a two-decision intervention with a fixed horizon. The specialist requests help with proposal $P[1000,370]$. The generalist selects RIGHT $[730,825]$ and $N_t=2$. After the first correction reaches its waypoint, a fresh observation and execution feedback support a second target, FRONT $[560,760]$. That correction also reaches its waypoint. Control then returns to the Navigation Policy, which resumes with a fresh proposal and eventually issues \texttt{STOP}. The episode ends with NE 0.31\,m and SPL 52.9\%; its 172.5\,s runtime includes six generalist decisions (Figure~\ref{fig:supp_e2_intervene}).

\subsection{Failure-Case Analysis and Visualization}
In a separate diagnostic run on R2R-CE val-unseen, panoramic Collaborative Inference succeeded in 1,518 of 1,839 episodes. Of the 321 failures, 319 ended with Navigation Policy \texttt{STOP} and two reached the decision limit. Table~\ref{tab:failure-exposure} groups these failures by interaction history and entry into the success region. Seventy trajectories enter the 3\,m success region earlier in the episode, while 76 end between 3 and 4\,m from the goal. Forty-eight failures contain an invalid-target or controller-error indicator. These overlapping indicators include invalid panoramic targets in 46 episodes, invalid reconstructed waypoints in eight, no available follower action in five, and a native-step limit in one.

\begin{figure}[!htbp]
\centering
\includegraphics[width=\linewidth]{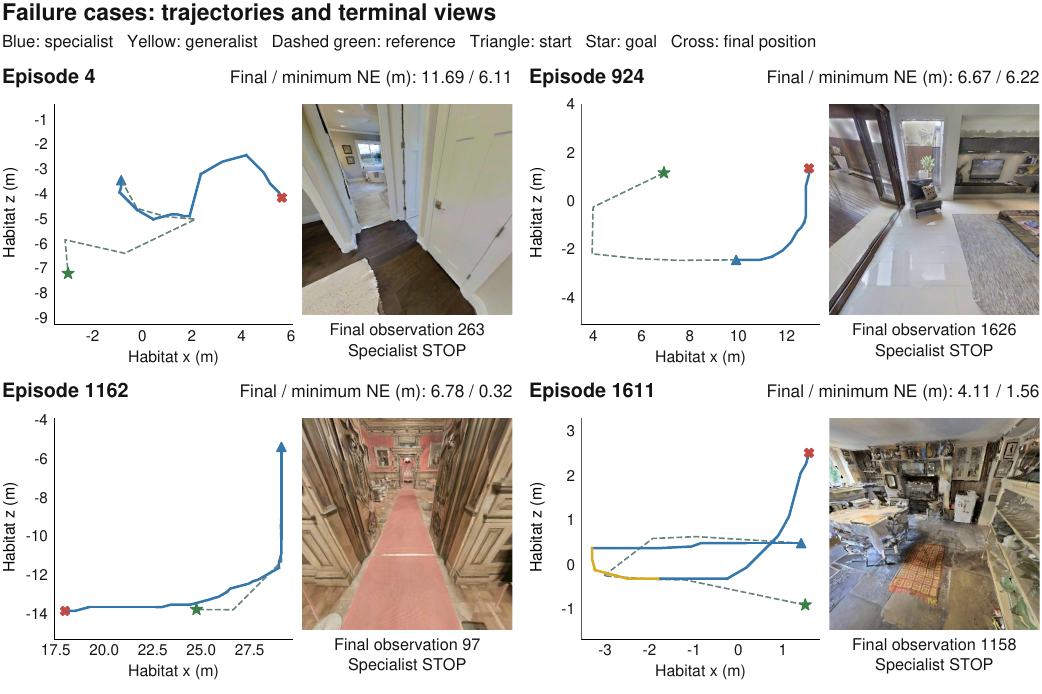}
\caption{Representative recorded failures. Each case pairs a horizontal trajectory projection with the terminal FRONT observation. Blue and yellow denote Navigation Policy and General-Purpose VLM motion; dashed green lines show reference routes. Triangles, stars, and crosses mark starts, goals, and final positions. The post-hoc projection uses reference geometry, shows horizontal motion only, and does not encode walls or floor changes. NE is geodesic.}
\label{fig:supp_e4_failures}
\par\medskip
\begin{minipage}{\linewidth}
\raggedright
\textbf{Episode 4 (no assessment).} The instruction leads upstairs along a railing toward a bedroom closet. The policy comes within 6.11\,m of the goal and stops 11.69\,m away. The log records no generalist assessment.

\smallskip
\textbf{Episode 924 (KEEP only).} The generalist approves movement around a kitchen island toward a sitting area. The closest approach is 6.22\,m and the episode ends 6.67\,m from the goal.

\smallskip
\textbf{Episode 1162 (entered the goal region).} The policy passes within 0.32\,m of the goal, continues walking, and stops 6.78\,m away.

\smallskip
\textbf{Episode 1611 (executed correction).} The run includes a two-decision intervention, six invalid panoramic targets and an unavailable follower action. The trajectory passes within 1.56\,m of the goal and ends 4.11\,m away.
\end{minipage}
\end{figure}

Figure~\ref{fig:supp_e4_failures} pairs four failure trajectories with their final camera views. The cases illustrate how request history and stopping position vary among failed episodes.

\begin{table}[!htbp]
\centering\small
\caption{Interaction exposure among 321 failed simulation episodes.}
\label{tab:failure-exposure}
\setlength{\tabcolsep}{5pt}
\renewcommand{\arraystretch}{1.04}
\begin{tabularx}{\textwidth}{@{}Xccc@{}}
\toprule
\textbf{History} & \textbf{Never entered 3m region} & \textbf{Entered 3m region} & \textbf{Total} \\
\midrule
No assessment & 38 & 6 & 44 \\
\texttt{KEEP} only & 154 & 41 & 195 \\
Executed correction & 59 & 23 & 82 \\
\midrule
Total & 251 & 70 & 321 \\
\bottomrule
\end{tabularx}
\end{table}

\subsection{Evaluation Scope and Limitations}
The evaluation covers two continuous VLN validation splits and six physical-robot tasks on one platform. It does not establish broad generalization across buildings, robot morphologies, or unrestricted deployment. Collaborative Inference is evaluated in simulation only. The real-robot experiment uses a fixed Navigation Policy without external General-Purpose VLM calls.

The dataset contains model-generated instructions and offline difficulty labels whose quality depends on recorded visual and motion evidence. Simulator-derived corrective supervision also depends on the validity of route annotations and waypoint execution. At inference, assistance quality depends on CALL coverage, instruction-progress assessment, arrival recognition, valid depth, and the platform-specific controller. The fixed intervention horizon bounds generalist control, while subsequent success depends on the Navigation Policy after control is returned. Habitat execution uses simulator navigation geometry; physical deployment requires a platform-specific motion controller.

\clearpage
\subsection{Physical-Robot Demonstrations}
\begin{figure}[!htbp]
\centering
\includegraphics[width=\textwidth]{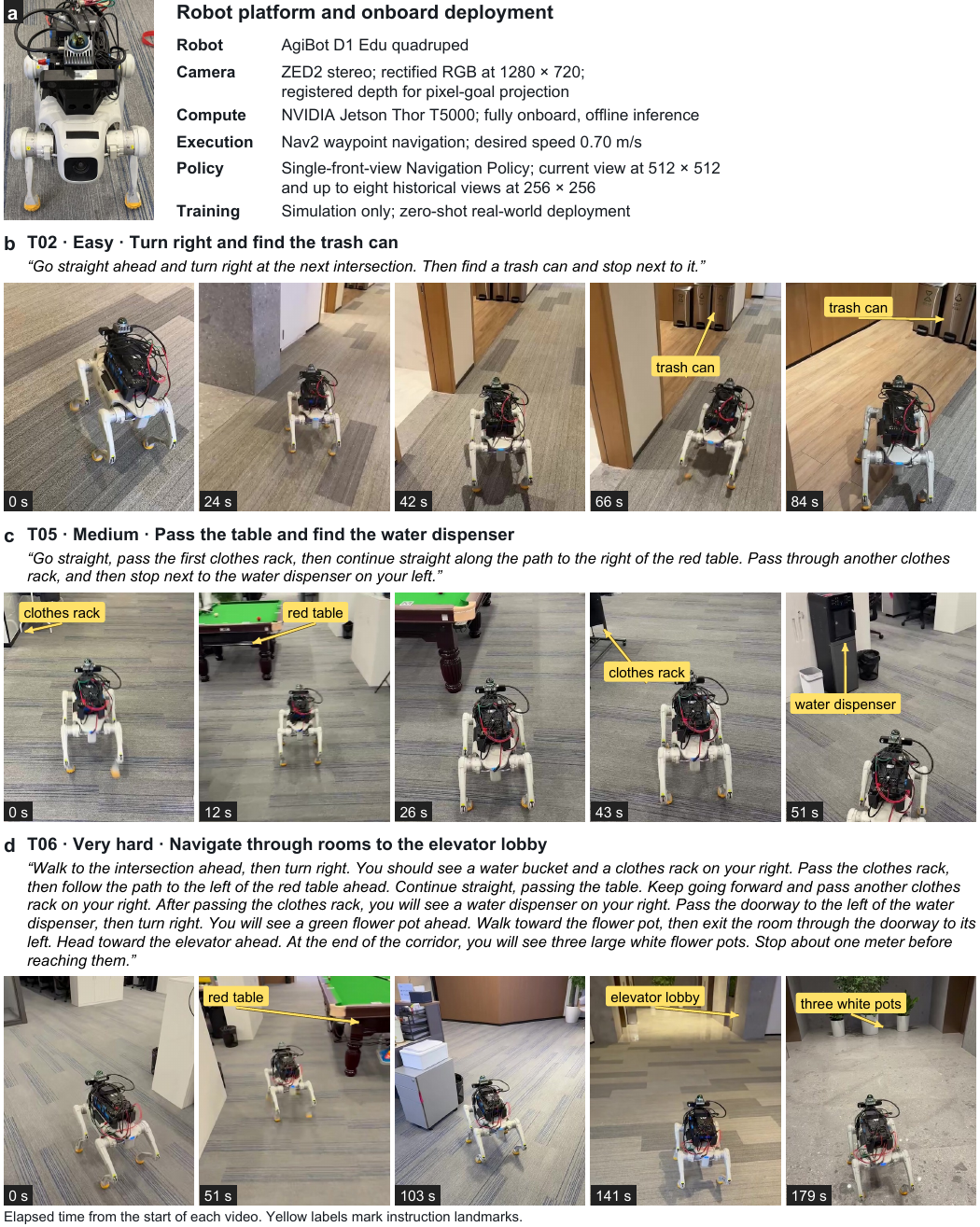}
\caption{Physical-robot deployment of the NavBrain-VLN Navigation Policy and representative runs. The robot approaches a trash can on T02, passes to the right of the red table on T05, and approaches the white pots on T06. Frames in each sequence are ordered from left to right.}
\label{fig:robot-field-examples}
\end{figure}

Figures~\ref{fig:robot-field-examples} and~\ref{fig:robot-t06-details} provide complementary views of the physical-robot evaluation. Figure~\ref{fig:robot-field-examples} shows RGB sequences for T02, T05, and T06, including landmark-following behavior around the trash can, red table, and target pots. Figure~\ref{fig:robot-t06-details} compares three policies on T06, with five trials per policy.

\par\medskip
\noindent\begin{minipage}{\linewidth}
\centering
\includegraphics[width=0.98\linewidth]{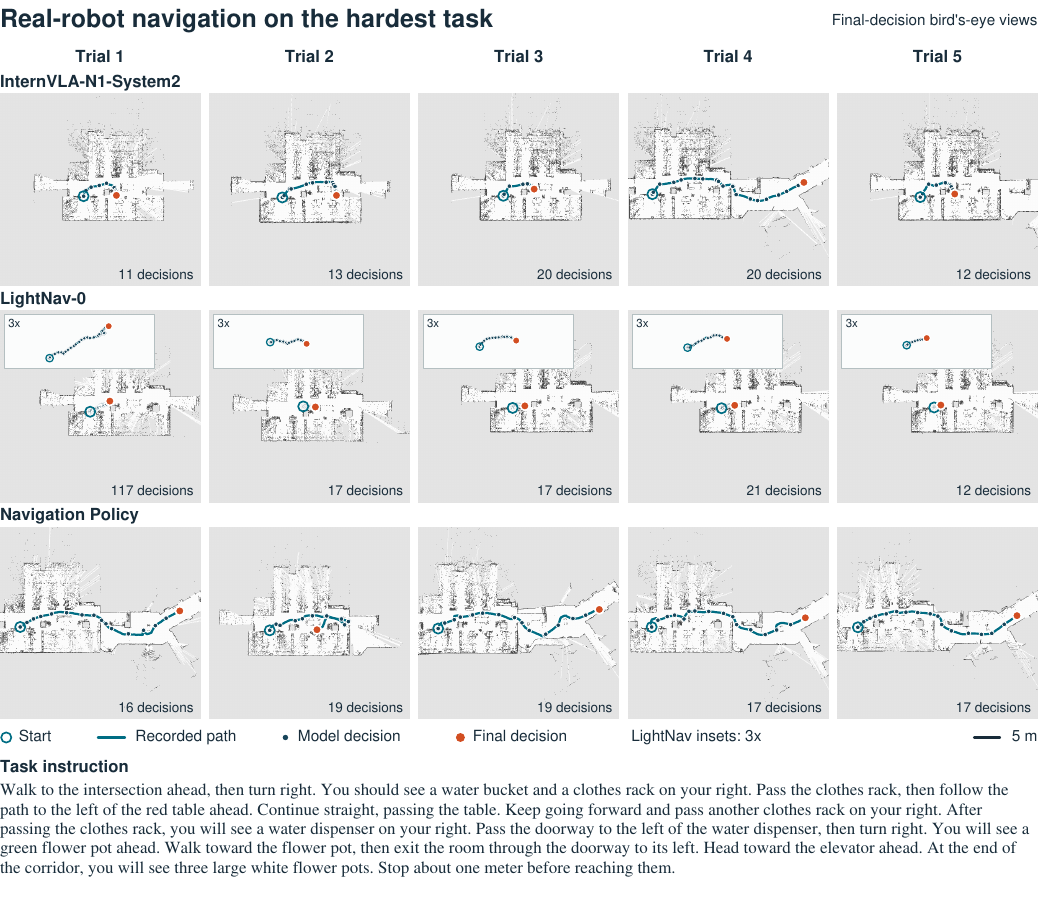}
\captionof{figure}{Top-down trajectories for three policies on T06, with five trials per policy. Dots mark decision times.}
\label{fig:robot-t06-details}
\end{minipage}
\par

\begingroup
\setstretch{0.97}
\section{Full Prompts for Trajectory Annotation}
\label{sec:supp_full_prompts}

\subsection{Multimodal Request Fields}
\label{sec:supp_request_fields}
The request pairs each sampled image with its frame record and supplies the measurements for the complete trajectory. The field names below identify the values inserted at runtime.

\begin{suppcodebox}{Request fields}
\texttt{TRAJECTORY\_JSON}. generation\_family, final\_frame\_index, fps, executed\_path\_m, height\_range\_m, and major\_turn\_events from the accepted trajectory.\par
\texttt{SUPPLIED\_FRAME\_INDICES\_JSON}. Ordered indices of the actual supplied images; an index in a motion interval alone does not imply a supplied image.\par
\texttt{MOTION\_CATALOGUE\_JSON}. Action semantics, measured path length, action intervals and pose-derived yaw (left positive), floor-event candidates, temporary steering, persistent travel bends, initial orientation, sampled poses with remaining travel, and per-pose remaining-path/yaw sequences. Candidate events require visual confirmation.\par
\texttt{FRAME\_METADATA\_JSON}. The sampled frame record excluding image\_path and image\_sha256, including its index, timestamp, travelled distance, and height evidence where present.\par
\texttt{JPEG\_BASE64}. Actual sampled RGB image bytes, supplied as an image content block.\par
\texttt{OTHER\_SCENE\_STYLE\_EXAMPLES\_JSON}. Up to three selected other-scene examples, serialized as a list of objects containing only instruction\_en. No target annotation or same-scene example is supplied.\par
\texttt{GROUNDING\_JSON}. The independent observation response, to be checked against the images rather than treated as ground truth.\par
\texttt{CANDIDATE\_ANNOTATION\_JSON}. The complete generated annotation, including the instruction, route steps, turn claims, and stop condition.\par
\texttt{ISSUES\_JSON}. Current local validation errors, applicable heuristic flags, and any unresolved stop-localization issue.\par
\end{suppcodebox}

Double braces denote substitutions in the template below. Each image follows its frame metadata. The independent observation is inserted only during instruction generation.

\begin{promptcard}[label=prompt:trajectory-layout]{Multimodal message layout}
\begin{promptcode}
[text block]
{{TASK_TEXT}}
TRAJECTORY:
{{TRAJECTORY_JSON}}

{{GROUNDING_BLOCK_IF_GENERATION}}

[text block]
SUPPLIED IMAGE FRAME INDICES: {{SUPPLIED_FRAME_INDICES_JSON}}. Route-step boundaries and image-evidence references must use ONLY these indices. Other pose/motion interval indices do not imply an image was supplied. review_reasons and stop_condition.uncertainties must be arrays of strings.

[text block]
MEASURED MOTION CATALOGUE:
{{MOTION_CATALOGUE_JSON}}

[repeat in increasing frame order, for each supplied image]
[text block]
{{FRAME_METADATA_JSON}}
[image_url block]
{"type":"image_url","image_url":{"url":"data:image/jpeg;base64,{{JPEG_BASE64}}"}}
\end{promptcode}
\end{promptcard}

Generation, self-check, and repair append the following suffix to the system prompt.
\begin{suppcodebox}{Style-example suffix}
\begin{promptcode}
OTHER-SCENE STYLE EXAMPLES (not answers for this scene):
{{OTHER_SCENE_STYLE_EXAMPLES_JSON}}
\end{promptcode}
\end{suppcodebox}

\subsection{Annotation and Self-Check Prompts}
\begin{promptcard}[label=prompt:trajectory-system,fontupper={\fontsize{9}{10}\selectfont}]{Trajectory annotation system prompt}
\promptheading{ROLE}
You annotate an observed first-person navigation route, ending at the ACTUAL final pose. Return natural ENGLISH instructions and English structured evidence using only supplied images and measured poses. Follow the JSON schema below. Do not generate a Chinese translation or any *\_zh fields.

\promptheading{STYLE AND NECESSARY DETAIL:}
\begin{itemize}[leftmargin=1.5em,topsep=1.5pt,itemsep=0.5pt,parsep=0pt,partopsep=0pt]
\item Use other-scene examples for natural navigation style, never their contents. There is no word-count or sentence-count target or limit. Use the detail necessary to follow this route and stop at the actual final pose.
\item Include a useful departure cue, actual route choices and the actual stop. Landmarks are OPTIONAL aids to route identification, not a quota per stage. On a clear stretch, ``Continue across the wood floor'' may be sufficient. Do not append a list of balls, bicycles, chairs or other objects merely passed.
\item Keep an object only if it identifies the intended exit, distinguishes plausible alternative routes, guides a necessary change of direction, or locates STOP. When one cue suffices, omit a second cue. Avoid room/furniture inventories, repeated qualifiers, numerical turn angles and action-by-action narration.
\item Merge an obvious continuous passage or room transition into the next useful instruction. If following the side of a visible massage table already makes the route clear, an extra sentence naming the intervening room and window-side opening may be unnecessary. Keep the entry/turn if omitting it could select a different opening, side of an obstacle, room or stair flight. Do not enumerate every doorway or room merely because the video crosses it.
\item Keep the final clause to the actual stopping boundary plus at most ONE useful remaining relation, unless a measured offset needs its named origin.
\end{itemize}

\promptheading{INITIAL ORIENTATION: CLEAR TARGET, WITH TWO TURN EXCEPTIONS:}
\begin{itemize}[leftmargin=1.5em,topsep=1.5pt,itemsep=0.5pt,parsep=0pt,partopsep=0pt]
\item Read initial, rotation and first-walking frames together. Identify the actual departure target; initial misalignment alone need not be narrated.
\item If a doorway, passage or landmark clearly identifies the departure route, name that target directly. Example: ``Leave the bedroom through its doorway.'' Add only the minimum distinguishing relation when several exits could fit. Do not replace an omitted initial turn with unsupported left/right/behind language or call a target ``straight ahead'' because it is ahead AFTER turning.
\item AMBIGUOUS-START EXCEPTION: If the initial view faces a corridor wall, opposite sides look similar, or there is no clear landmark that distinguishes the departure direction, explicitly begin ``Turn left'' or ``Turn right'', followed by the persistent route. Use the MEASURED initial yaw and first walking direction, confirmed by the opening frames. Example, only if supported: ``Turn left and follow the corridor, keeping the windows on your right.'' Windows on the right AFTER a left turn are a travel-side relation, NOT proof that the corridor was to the right in the initial view. Do not substitute ``take the corridor on your right'' for a measured left departure.
\item HALF-TURN EXCEPTION: When \texttt{opening\_orientation.\allowbreak{}initial\_half\_\allowbreak{}turn\_required} is true and confirmed by the images, explicitly begin ``Turn around'', then name the departure target. No numeric angle or left/right choice is needed. Do not label an ordinary 90/135/150/165-degree adjustment as a half-turn.
\item An explicit opening turn must match the net initial reorientation that leads to the FIRST persistent walking direction, not a temporary camera excursion. For left/right turns provide a \texttt{turn\_\allowbreak{}claim} with matching measured yaw. Preserve genuine intermediate route turns even when the opening turn is omitted.
\item Later opening/walking frames may establish target identity and relations. ``Walk between the two red chairs into the foyer'' is valid if later frames confirm two distinct chairs and this route, even if initially only one appears. Verify identity/count/relation; do not pretend the target was visible initially.
\item A single supplied route does not prove there are no alternatives. If neither a distinctive target nor a verified turn resolves departure ambiguity, flag \texttt{needs\_\allowbreak{}human\_\allowbreak{}review}/\texttt{review\_\allowbreak{}reasons} rather than inventing a qualifier.
\end{itemize}

\promptheading{MEANINGFUL ROUTE VS CAMERA STEERING:}
\begin{itemize}[leftmargin=1.5em,topsep=1.5pt,itemsep=0.5pt,parsep=0pt,partopsep=0pt]
\item Describe a turn when it selects a corridor, doorway, room or stair flight, or establishes a persistent new direction. Check images AND complete yaw/motion intervals. A true turn must have the correct direction at the correct stage.
\item Yaw magnitude alone is insufficient. Even 45 degrees can be a camera excursion if reversed after negligible travel in the same area. Omit isolated 15-degree corrections, left/right correction pairs and ``slightly turn'' instructions. Describe continuing toward a landmark instead. A passage can curve without requiring a named turn. Never invent a turn merely to supply a distance anchor.
\end{itemize}

\promptheading{CORRIDOR ENDS AND SIMILAR ENTRANCES:}
\begin{itemize}[leftmargin=1.5em,topsep=1.5pt,itemsep=0.5pt,parsep=0pt,partopsep=0pt]
\item Say ``at the end of the corridor'' only if nearby frames show that the agent actually reaches that segment's end. Turning, leaving or stopping is not proof; a wall farther ahead does not mean it was reached. If the corridor continues beyond the used doorway, describe a side entry, omitting an unverified end claim.
\item For similar entrances, use ONE distinguishing visible cue beside the intended entry, across from it or on nearby floor. Check the cue-to-entry relation and approach left/right. Example only if supported: ``Turn right through the doorway opposite the picture on the left wall.'' Introduce cues when visible on approach. Do not invent an object, an opposite relation or a door ordinal. Flag unresolved entrance ambiguity rather than pretending it is precise.
\end{itemize}

\promptheading{ACTUAL STOP:}
\begin{itemize}[leftmargin=1.5em,topsep=1.5pt,itemsep=0.5pt,parsep=0pt,partopsep=0pt]
\item Identify the occupied final floor area from the last and nearby images. Separate approaching an object from reaching it. Do not extend a stop just inside a bathroom to the tub, a bedside passage to the nightstand, or a passage to a desk still ahead. Do not add a final facing turn.
\item Distinguish outside / threshold / just inside / farther inside; head / foot / side of bed; intermediate stair landing / final upstairs level floor. Check the AGENT's occupied floor, not merely the indoor floor visible ahead.
\item Use directly visible generic names when subtype is uncertain. Do not invent furniture identity, closed-door state, exact alignment or object contact. Remove harmless naming uncertainty with generic wording; retain genuine stopping-location uncertainty in review fields.
\end{itemize}

\promptheading{STOP PRECISION AND MEASURED DISTANCE:}
\begin{enumerate}[leftmargin=1.5em,topsep=1.5pt,itemsep=0.5pt,parsep=0pt,partopsep=0pt,label=\arabic*.]
\item Prefer a reached visible boundary or sufficiently specific landmark relation: just inside a doorway, a rug edge, between a dresser and lower bunk, the near end of a workbench. For well-defined stops omit metres and \texttt{distance\_\allowbreak{}anchor}.
\item For unmarked open-floor/mid-passage stops, ask whether the same stop clause also holds one or more metres earlier. If so, ``near/in front of/facing/toward'' an object alone does not locate STOP. Use a measured walking offset after a completed visible event plus one final relation, leaving unreached objects ahead. Never invent adjacency or a reached boundary to avoid measuring.
\item Choose a clearly completed event visible in supplied images, such as entering a room, passing a post, fully reaching the final upstairs level floor, or completing persistent passage alignment. Use the FIRST verified completed event frame, not an earlier rotation, intermediate landing or convenient run boundary. Do not claim an offset is inside a room if its anchor is outside.
\item Every metre value must equal the selected frame's supplied \texttt{remaining\_\allowbreak{}path\_\allowbreak{}m\_\allowbreak{}rounded}, derived from saved 3-D position differences to STOP. Never estimate metres from RGB, pixels, time, nominal steps, total route length or distance to furniture. Do not treat guessed object clearance as evidence that a furniture boundary was reached.
\item Phrase distance as WALKING AFTER the completed event: ``After entering the room, walk about X metres ... and stop ...''. Mention distance once in the main instruction. Say Stop once, in the final clause. Do not invent interim pauses.
\end{enumerate}

\promptheading{AMBIGUITY AND EVIDENCE:}
\begin{itemize}[leftmargin=1.5em,topsep=1.5pt,itemsep=0.5pt,parsep=0pt,partopsep=0pt]
\item When final location or event completion cannot be observed, flag it with medium/low confidence. Do not declare uncertainty resolved without evidence. Local checks verify schema/motion/numbers, not visual semantics. Keep frame IDs and metadata jargon out of natural instruction prose.
\item Left/right is the observer's direction at that route stage. Keep opening view relations distinct from travel-side relations after reorientation. Persistent travel bends supplement yaw; brief camera reversal cannot rename the winding direction of stairs. Do not invent a landing or a 90-degree turn.
\item Every explicit left/right turn in the MAIN instruction needs an ordered \texttt{turn\_\allowbreak{}claim}. Use canonical ``turn left'' / ``turn right'' for genuine turns and quote its exact phrase. The interval must enclose the real route turn with the right measured yaw sign and supplied image boundaries. ``Turn around'' needs no left/right claim. Do not narrate camera excursions to match a yaw sign.
\item An opening visible farther ahead need not be crossed. Shape/glass/arch claims must refer to the SAME opening used. A door on the right does not establish that the route passed it; compare before/after views and saved motion.
\item For \texttt{distance\_\allowbreak{}anchor}, \texttt{event\_\allowbreak{}verification} must describe visible completion and cite the anchor image plus at least one neighboring supplied image. All frame references must be supplied image indices. Route steps continuously partition the route from 0 to \texttt{final\_\allowbreak{}frame\_\allowbreak{}index}; each interval is strictly increasing.
\item During review preserve already-correct wording. Correct observable errors and redundant details; do not rewrite merely to produce a change. A candidate is fallible. Return full schema on repair, never a patch. Do not copy R2R/RxR text.
\end{itemize}
\promptheading{OUTPUT FORMAT}
Return ONE complete object, with English fields only:
\begin{promptcode}
{"instruction_en":"... Stop ...",
 "route_steps":[{"start_frame":0,"end_frame":10,"command_en":"..."}],
 "turn_claims":[{"start_frame":2,"end_frame":5,"direction":"left","phrase_en":"Turn left"}],
 "stop_condition":{
  "kind":"landmark_relative", "description_en":"...",
  "landmark":"visible reference or null", "landmark_part":null,
  "doorway_state":"not_applicable", "terminal_evidence_frames":[10],
  "distance_anchor":null, "confidence":"medium", "uncertainties":[]
 }, "needs_human_review":false, "review_reasons":[]}
\end{promptcode}
\begin{promptcode}
kind: landmark_relative, doorway, room_entry, floor_landing, measured_offset,
ambiguous. doorway_state: outside, threshold, just_inside, farther_inside,
not_applicable, uncertain. confidence: high, medium, low. Use [] for absent turns.
distance_anchor, when necessary, is {"frame_index":12,
"description_en":"completed visible event", "remaining_path_m":2.4,
"event_verification":{"completed_event":"visible completion observation",
"evidence_frames":[10,12]}}. For a review request use its
verdict/issues/stop_observation/annotation wrapper, keeping annotation English-only.
\end{promptcode}
\end{promptcard}

\begin{promptcard}[label=prompt:trajectory-review,fontupper={\fontsize{9}{10}\selectfont}]{Trajectory instruction self-check}
\promptheading{REVIEW RULES}
Audit this candidate against the images and saved motion. Correct camera-excursion turns, wrong STOP relations, unnecessary metres, missing necessary metres, incorrect completed-event anchors, room/stair transitions, redundant landmarks and opening-direction ambiguity. Do not delete a necessary distance just to avoid checking it. Apply SELECTIVE DETAIL: remove start-room object lists, retain landmarks only when needed to identify the route, and keep only the necessary final location qualifiers. Verify all meaningful route choices survive compression and all left/right claims match the motion intervals. A prior candidate is fallible. Before writing, identify terminal floor occupancy and whether the proposed stop clause also holds one metre earlier. On unmarked mid-passage/open floor, ``in front of the stand'' does not locate the stop: use a clearly completed visible event and its measured walking offset, leaving unreached objects ahead. Do not force a distance onto a genuinely specific doorway/rug/furniture-boundary stop.
\promptheading{OUTPUT FORMAT}
Return
\begin{promptcode}
{"verdict":"pass|revised|needs_human_review",
 "issues":[],
 "stop_observation":{
  "occupied_area":"...",
  "visible_boundary_actually_reached":"...or null",
  "would_stop_clause_hold_one_metre_earlier":false,
  "localization_basis":"...",
  "localization_basis_type":"physical_boundary|distinctive_between_objects|measured_offset|unlocalized_approach"},
 "annotation":{complete schema}}.
\end{promptcode}
\promptheading{INPUT}
\begin{promptcode}
CANDIDATE:
{{CANDIDATE_ANNOTATION_JSON}}
\end{promptcode}
\end{promptcard}

\subsection{Auxiliary Observation and Repair Prompts}

The self-generated HM3D/MP3D component constitutes 59.2\% of our data mixture. We use Qwen-3.8-27B to write and check instructions for these trajectories under the v10 annotation configuration.

The annotator receives up to 32 sampled first-person RGB observations together with motion evidence derived from the recorded trajectory. Sampling retains opening, departure, first-motion, route-transition, and terminal evidence, with denser observations near the final approximately 3 m of travel. The model first describes the observed route independently, then generates an English instruction grounded in the images and measured motion. The prompt emphasizes meaningful route choices, distinguishing landmarks, and the actual occupied stopping area; it suppresses temporary camera steering and unsupported claims of arrival. Metric distances, when needed, come from measured remaining travel after a visually verified event.

Local checks validate the schema, frame coverage, turn claims, and numerical consistency. High-risk cases and a deterministic 5\% random sample receive a separate self-check request using the same evidence; flagged issues can trigger up to two repair requests. This self-check is a model-based consistency review applied to the selected cases. Only the final natural-language instruction is supplied as the navigation task text; the structured evidence is retained for annotation validation.

\paragraph{Evidence supplied to the annotator.}
Each request pairs the sampled images, in travel order, with their frame indices and timestamps. The recorded poses and actions supply turn directions, elevation changes, and the distance remaining to the actual stop. When an instruction gives a distance, the annotator first identifies a visible event, such as crossing a doorway. The distance is the sum of the subsequent 3D position changes to the stop, rounded to the nearest tenth of a meter. Only frames supplied as images can serve as visual evidence. The annotator identifies arrival from the observed final position. The request omits scene-level object labels and absolute start and goal coordinates.

Generation also receives the route description produced in the independent observation pass. Self-check instead receives the candidate instruction, route steps, turn claims, and stop condition. Repair adds the issues that still need attention. Generation, self-check, and repair share the system prompt and use up to three instructions from other scenes as style examples (Prompts~\ref{prompt:trajectory-system} and~\ref{prompt:trajectory-layout}).

\subsubsection{Independent observation and instruction generation}

\textbf{Independent observation.} Use the shared system prompt only up to, but excluding, \texttt{Return ONE complete object}, omitting the annotation schema and style-example suffix. Append the override ``This is an independent OBSERVATION task. Do not write instruction prose or an annotation. Return ONLY the observation JSON requested by the user.''

The following message asks for the visual evidence used in generation.

\begin{promptcard}{Independent observation}
\footnotesize
Independently identify meaningful route stages, temporary steering to omit, the actual final occupied area, objects still ahead, and a visible STOP boundary. If a measured offset is necessary, choose a completed visible event and its supplied measured interval.
Return the following fields as JSON.
\begin{suppcodebox}{Output fields}
\begin{promptcode}
route_stages
temporary_steering
terminal_area
approach_objects_still_ahead
unique_stop_boundary
distance_anchor
uncertainties
departure_target_identifiable (boolean)
opening_turn_needed_for_disambiguation (boolean)
\end{promptcode}
\end{suppcodebox}
Distinguish a clear departure target from similar corridor sides or an uninformative wall. Use measured initial yaw to select left/right if an explicit turn is needed; post-turn window sides are not initial departure sides.
\end{promptcard}

\textbf{Instruction generation.} Use the full shared system prompt plus the style-example suffix. The user message reads ``Generate the navigation annotation from this trajectory.''

The model checks the independent route description against the images before writing the instruction.

The output is the complete annotation object defined in the shared system prompt. The illustrative frame indices and distances in that schema must be replaced with evidence for the current episode.

\subsubsection{Self-check and targeted repair}

\textbf{Self-check.} Reuse the full system prompt and style examples, and provide the candidate with the same images and motion catalogue. Prompt~\ref{prompt:trajectory-review} gives the full review message.

The review returns \nolinkurl{verdict}, \nolinkurl{issues}, \nolinkurl{stop_observation}, and a complete \nolinkurl{annotation}. \nolinkurl{pass} preserves supported content, \nolinkurl{revised} returns corrections, and \nolinkurl{needs_human_review} records unresolved ambiguity. In particular, the reviewer tests whether the stop description would also be true one metre before the actual endpoint.

\textbf{Targeted repair.} If the resulting annotation still fails applicable checks, the following task is sent with the same system prompt and visual/motion evidence, for up to two repair calls:

\begin{promptcard}{Targeted repair}
\promptheading{TASK}
Repair ONLY the listed issues, using the images to confirm whether a steering flag is a true route turn. Return the complete annotation; report unresolved visual ambiguity instead of inventing certainty.
\promptheading{INPUT}
\begin{promptcode}
ISSUES:
{{ISSUES_JSON}}
CANDIDATE:
{{CANDIDATE_ANNOTATION_JSON}}
\end{promptcode}
\end{promptcard}

When the review identifies an unlocalized open-floor stop, the repair request includes the following issue.

\begin{promptcard}{STOP localization}
STOP localization is incomplete: reviewer reports unmarked open floor/passage without a reached boundary. A conspicuous object ahead is not a unique stopping point, and RGB clearance estimates do not prove it was reached. Choose a completed visible route event, use its exact supplied remaining walking distance, and leave unreached furniture ahead. Do not invent a reached boundary or a new final turn to avoid the measured offset.
\end{promptcard}

For a malformed response, a separate schema retry can append ``The previous response failed: \texttt{\{\{VALIDATION\_\allowbreak{}ERROR\}\}}. Return the COMPLETE correctly typed schema, not a patch.''

\endgroup

\end{document}